%% file: main.tex
\documentclass[11pt,a4paper]{article}
\usepackage[utf8]{inputenc}
\usepackage[american]{babel}
\usepackage[superscript,nomove]{cite}
\usepackage{amsmath,amssymb,amsfonts}
\usepackage{algorithmic}
\usepackage{graphicx}
\usepackage{textcomp}
\usepackage{booktabs}
\usepackage{numprint}
\usepackage{authblk}
\def\BibTeX{{\rm B\kern-.05em{\sc i\kern-.025em b}\kern-.08em
    T\kern-.1667em\lower.7ex\hbox{E}\kern-.125emX}}
\usepackage{soul}
\usepackage[hyphens]{url}
\usepackage{breakurl}
\usepackage{float}
\usepackage{hyperref}
\usepackage{subfig}
\usepackage{longtable}
\usepackage[table]{xcolor}
\usepackage{multirow}
\usepackage[font={small},labelfont={bf}]{caption}
\usepackage[misc]{ifsym}
\usepackage{sectsty}
\usepackage[most]{tcolorbox}
\usepackage[margin=1in]{geometry}
\usepackage{fontawesome5}
\usepackage[mathlines]{lineno}

\definecolor{darkblue}{rgb}{0.0, 0.0, 0.6}
\definecolor{darkerblue}{rgb}{0.0, 0.0, 0.4}
\definecolor{darkcyan}{rgb}{0.0, 0.6, 0.6}
\definecolor{darkercyan}{rgb}{0.0, 0.4, 0.4}
\definecolor{darkerbluegray}{RGB}{67, 106, 161}
\definecolor{darkestbluegray}{RGB}{27, 66, 121}
\definecolor{darkred}{rgb}{0.6, 0.0, 0.0}
\definecolor{darkerred}{rgb}{0.4, 0.0, 0.0}
\definecolor{darkgreen}{rgb}{0.0, 0.4, 0.0}
\definecolor{darkergreen}{rgb}{0.0, 0.3, 0.0}
\definecolor{darksalmon}{rgb}{0.71, 0.39, 0.28}
\definecolor{darkersalmon}{rgb}{0.61, 0.29, 0.18}
\definecolor{darkpurple}{rgb}{0.5, 0.0, 0.5}
\definecolor{darkerpurple}{rgb}{0.4, 0.0, 0.4}
\definecolor{darkteal}{rgb}{0.0, 0.4, 0.4}
\definecolor{darkerteal}{rgb}{0.0, 0.3, 0.3}
\definecolor{darklavender}{rgb}{0.5294, 0.3020, 0.4745}
\definecolor{darkviolet}{RGB}{122, 65, 145}
\definecolor{darkyellow}{rgb}{0.5, 0.5, 0.0}
\definecolor{darkpink}{rgb}{0.7, 0.0, 0.5}
\definecolor{darkerpink}{rgb}{0.6, 0.0, 0.4}
\definecolor{black}{rgb}{0.0, 0.0, 0.0}
\definecolor{white}{rgb}{1.0, 1.0, 1.0}
\definecolor{darklime}{RGB}{102, 153, 0}
\definecolor{darkerlime}{RGB}{92, 123, 0}
\definecolor{evendarkerlime}{RGB}{67, 89, 0}
\definecolor{mednext}{HTML}{7d2727}
\definecolor{swinunetr}{HTML}{404d2e}
\definecolor{transunet}{HTML}{3b3f47}
\definecolor{maincolor}{HTML}{3f007d}

\begingroup\lccode`~=`_
\lowercase{\endgroup\def~}#1{_{\scriptscriptstyle#1}}

\AtBeginDocument{\mathcode`_="8000 \catcode`_=12 }

\makeatletter
\renewcommand{\@seccntformat}[1]{}
\newcommand{\sectionn}{\@startsection{section}{1}{0mm}%
                                {-\baselineskip}%
                                {0.5\baselineskip}%
                                {\normalfont\large\bfseries\MakeUppercase}}%
\makeatother

\sectionfont{\fontsize{18}{18}\selectfont}

\hypersetup{breaklinks,hidelinks=true,colorlinks=true,citecolor=maincolor,linkcolor=maincolor,urlcolor=darkerteal}

\newcommand\mname{CLIFO}
\newcommand\mnames{\mname\ }
\newcommand\sfr[1]{\textcolor{maincolor}{#1}}

\title{\bfseries\huge \mname: A clinically guided foundation model for multi-level analysis of retinal optical coherence tomography
}

\author[1,2,{\normalfont\faEnvelope[regular]}]{Jos\'e Morano}
\author[1,2]{Botond Fazekas}
\author[1,2]{Taha Emre}
\author[1,2]{Georg Faustmann}
\author[2]{Pengwei Wang}
\author[3]{Stefan Sacu}
\author[1,2,{\normalfont\faEnvelope[regular]}]{Hrvoje Bogunovi\'c}

\affil[1]{\small Christian Doppler Laboratory for Artificial Intelligence in Retina, Institute of Artificial Intelligence, Center for Medical Data Science, Medical University of Vienna, Vienna, Austria}
\affil[2]{\small Comprehensive Center for AI in Medicine, Medical University of Vienna, Vienna, Austria}
\affil[3]{\small Department of Ophthalmology and Optometry, Medical University of Vienna, Vienna, Austria

\vspace{0.4em}

{\textsuperscript{\normalfont\faEnvelope[regular]}~\texttt{jose.moranosanchez@meduniwien.ac.at}, \texttt{hrvoje.bogunovic@meduniwien.ac.at}}
}

\date{%
}

\begin{document}

\maketitle

\input{paper.tex}

\clearpage

\bibliographystyle{naturemag}
\bibliography{references}

\clearpage

\nolinenumbers

\input{supplementary.tex}

\end{document}

%% file: paper.tex
\begin{abstract}
Optical coherence tomography (OCT) is fundamental for diagnosing retinal diseases.
Manual analysis requires inspecting each B-scan of the OCT volume and integrating the findings.
This process is highly laborious, limiting the full exploitation of OCT data in daily practice.
While OCT foundation models (FMs) have shown great potential, they are limited either by their reliance on generic self-supervised learning (SSL), or their inability to process volumetric data.
Here, we present \mname, a clinically guided FM for OCT.
\mnames is pretrained on a dataset with 350\,000 volumes and 78\,000 curated clinical reports using a two-stage process reflecting the hierarchical nature of OCT data and the clinical workflow.
First, a B-scan encoder is trained by combining SSL and pseudo-label supervision.
Then, a volume feature encoder learns to integrate B-scan features by predicting clinical reports.
We evaluated \mname's representations at all levels of the OCT data hierarchy (local, B-scan, and volume) using clinically relevant tasks from 28 public datasets, including diagnosis, retrieval, change detection, and segmentation.
\mnames outperforms existing FMs for OCT and generic SSL methods across all task types, especially for volume-level diagnosis in cross-dataset scenarios and low-data regimes.
\end{abstract}

\vspace{1.2cm}

According to recent estimates, more than 1.1 billion people worldwide are affected by vision impairment or blindness~\cite{burton2021lancet}.
Most of these cases are treatable or preventable if diagnosed early.
Some common causes of vision loss include retinal diseases, such as glaucoma~\cite{jayaram2023glaucoma} and age-related macular degeneration (AMD)~\cite{guymer2023age}, as well as systemic diseases, such as diabetes~\cite{wong2016diabetic} (in the form of diabetic retinopathy [DR]~\cite{teo2021global}), hypertension~\cite{wong2004hypertensive,wong2007hypertension}, and multiple sclerosis (MS)~\cite{he2019octmdms,suh2024oculomics}.

Traditionally, the diagnosis of these diseases relied mostly on the examination of the patient using slit-lamp or color fundus photography (CFP)~\cite{salmon2025kanski}.
These examinations provide a good overview of the retinal surface and its main structures, such as the optic nerve head and the retinal vessels.
However, 
diagnostic protocols are increasingly relying on optical coherence tomography (OCT)~\cite{huang1991optical}, a non-invasive modality that provides
cross-sectional images of the retina.
For instance, OCT has become the gold standard for
prevalent diseases such as AMD and diabetic macular edema (DME), a complication of DR~\cite{keane2014retinal,schmidt2016paradigm,aumann2019optical,schuman2024optical}.
Typically, cross-sectional OCT images (known as B-scans) are acquired in a raster pattern to produce a 3D volume.
This allows for the detailed visualization of the retinal layers and the subtle changes produced in them by pathological processes.
Importantly, many of these changes
are either invisible or cannot be reliably analyzed in CFP~\cite{salmon2025kanski}.

Despite its clinical benefits, the adoption of OCT has also introduced new challenges.
One of them is the volume of data to analyze, which is substantially larger than that produced by CFP.
This increases the effort needed for accurate assessment, and prevents the quantitative analysis of biomarkers.
For instance, the manual segmentation of some lesions (e.g., fluid deposits) can take
up to several hours~\cite{wilson2021validation}.
As a result, the full potential of OCT data cannot be feasibly utilized in clinical practice, and OCT analysis is often limited to qualitative assessment.

To address these challenges, several automated methods have been proposed.
The vast majority are based on artificial intelligence (AI) and, in particular, deep learning (DL)~\cite{lecun2015deep}.
Most DL methods for OCT are trained in a supervised manner on large datasets with manual annotations~\cite{schmidt2018artificial,viedma2022deep}.
However, the performance and generalization ability of these methods is greatly affected by the quantity and distribution of the annotated data used for training.
This has led to suboptimal performance on out-of-distribution data, such as images acquired with different devices or from different populations~\cite{viedma2022deep,zhou2023retfound,morano2025mirage}.

To mitigate the need for manually annotated data, alternative learning paradigms such as self-supervised learning (SSL)~\cite{morano2023self,zhou2023retfound,gholami2024self,qiu2024visionfm,morano2025mirage,liu2026octcube}, semi-supervised learning (Semi-SL)~\cite{lee2013pseudolabel,huang2023pseudosegrt,morano2025mirage}, and vision-language modeling (VLM)~\cite{yu2024urfound} have been explored.
These methods leverage unlabeled or partially labeled datasets to learn meaningful data representations.
Currently, a fundamental application of these 
methods is for the development of foundation models (FMs)~\cite{bommasani2021opportunities}:
large neural networks pretrained on massive datasets, so that they learn generalizable representations that can be adapted, with minimal tuning, to a wide range of downstream tasks~\cite{openai2024gpt4,zhou2023retfound,qiu2024visionfm,morano2025mirage}.

Existing FMs for OCT, such as RETFound~\cite{zhou2023retfound} and VisionFM~\cite{qiu2024visionfm}, have shown promising results in diagnosis, prognosis, and segmentation.
However, these models still present some limitations.
One of them concerns their pretraining SSL objectives, originally designed for natural images.
Whether self-distillation (iBOT)~\cite{zhou2021ibot,qiu2024visionfm} or masked-autoencoding (MAE)~\cite{he2022mae,zhou2023retfound}, these methods assume that images contain sufficient redundancy to support their pretext task: MAE relies on visible patches containing enough information to reconstruct masked ones, while iBOT (through global–local consistency) assumes that a local crop is broadly representative of the overall content of the image.
However, OCT volumes from different patients (or even from healthy and diseased eyes) share a highly conserved anatomical structure, with the same retinal layers, in the same order, differing mainly in localized deviations caused by pathology.
These differences are even more subtle in early stages of disease, when detection offers the best opportunity for treatment.
This pronounced redundancy makes the pretext tasks easy to solve without attending to pathology,
leaving little training signal to rare and subtle, but clinically decisive, regions.
An additional limitation of MAE is that it does not provide an explicit mechanism for learning global representations~\cite{he2022mae,zhang2023survey}.
Instead, these are typically obtained by pooling patch-level features post-hoc.
This pooling is sensitive to the average representation across patches, where the majority of tokens typically describe healthy anatomy, and only a few carry discriminative features (e.g., a small lesion).

\begin{figure}[p]
    \centering
    \includegraphics[width=\linewidth]{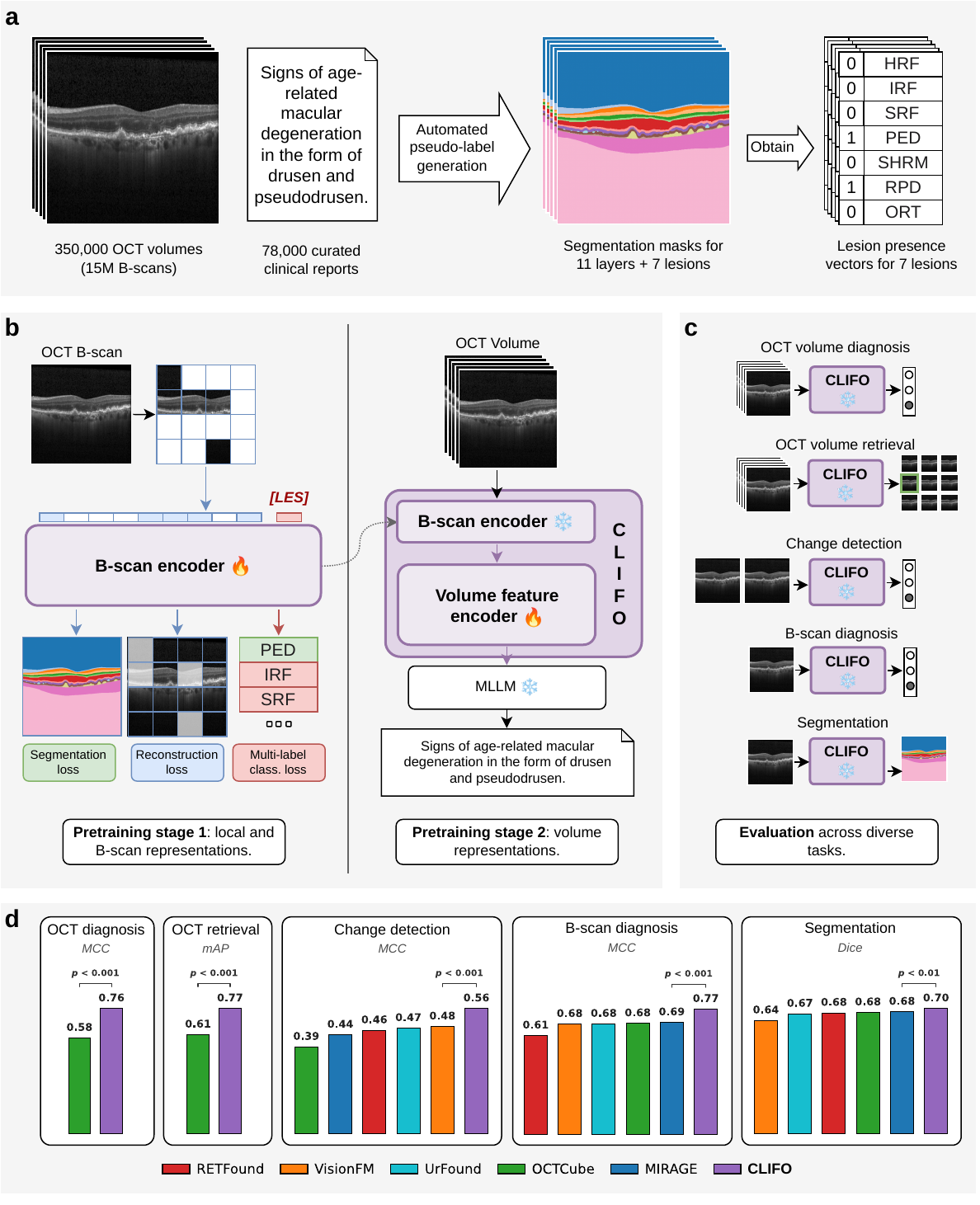}
    \caption{%
        \textbf{Overview of \mname, a \underline{cli}nically guided \underline{f}oundation model for retinal \underline{O}CT.}
        \textbf{a,} Pretraining dataset construction via automated pseudo-labeling and clinical report curation.
        \textbf{b,} Two-stage
        pretraining.
        Stage~1: The model learns to predict, from heavily masked B-scans, missing patches and their pseudo-labels.
        A learnable lesion token \texttt{[LES]} is used to predict the presence of each lesion.
        This double supervision makes the model learn strong global and local representations of B-scans.
        Stage~2: A volume feature encoder (VFE) is trained using a VLM setup.
        The VFE processes the features of all B-scans in a volume and produces a volume representation, which is fed to a multimodal large language model (MLLM) to generate its clinical report.
        This forces the VFE to learn highly semantic, clinically aligned representations.
        \textbf{c,} \mnames is evaluated across diverse downstream tasks spanning the full OCT data hierarchy: local, B-scan, volume.
        \textbf{d,} \mnames significantly outperforms all existing OCT foundation models across five evaluation axes.
    }%
    \label{fig:overview}
\end{figure}

More recently, some works have explored the use of clinically relevant information as a way to improve the clinical alignment of the learned representations.
MIRAGE~\cite{morano2025mirage} has shown that incorporating dense pseudo-labels during pretraining improves feature learning, with superior performance on B-scan diagnosis and segmentation tasks.
However, pseudo-labels were generated by an approach based on traditional image processing techniques~\cite{morano2025mirage,garvin2008intraretinal,antony2011automated}, which underperforms on diseased cases.
In addition, MIRAGE does not incorporate lesion information, which is arguably the most determinant for diagnosis.
As an alternative, UrFound~\cite{yu2024urfound} explored the use of clinical reports associated with OCT to guide pretraining.
However, this approach
pairs reports with individual B-scans, whereas clinical reports for OCT are associated with entire volumes.

Notably, all the aforementioned methods operate on individual B-scans, ignoring the volumetric nature of OCT as well as the fact that many clinical features are only visible when considering all B-scans~\cite{salmon2025kanski,oghbaie2024vlfatrollout,liu2026octcube}.
To address this, OCTCube~\cite{liu2026octcube} proposed an FM trained with 3D MAE~\cite{feichtenhofer2022videomae} that operates natively on OCT volumes.
While the results are promising, this model still presents the limitations of MAE-based approaches, and does not incorporate any clinically relevant information during pretraining, limiting the clinical alignment of its representations.
In addition, OCTCube is optimized and evaluated for a fixed number of B-scans per volume, which is not representative of the variability in daily practice, where the number of B-scans can range from a few to several hundred.

In this context, we present \mnames (Fig.~\ref{fig:overview}), a clinically guided foundation model for OCT.
\mnames is the first model to combine diverse, clinically relevant information (dense pseudo-labels, text supervision) and native 3D volume processing for learning strong representations at all levels of the OCT data hierarchy: local, B-scan, and volume.
Our model was pretrained on a large-scale dataset of around 350\,000 OCT volumes
and 78\,000 curated
clinical reports (Fig.~\ref{fig:overview}\sfr{a}).
In addition, we used a state-of-the-art (SOTA) layer and lesion segmentation model to produce segmentation pseudo-labels for every B-scan in the dataset.
For pretraining, we followed a process inspired by the hierarchical structure of OCT data and the clinical workflow:
for diagnosis, clinicians typically inspect each B-scan of the volume
to identify disease signs and biomarkers,
and then integrate this information to reach a final diagnosis at the volume level.
Our design consists of two stages reflecting this setup (Fig.~\ref{fig:overview}\sfr{b}).
First, a B-scan encoder (BSE) was pretrained using a layer- and lesion-guided learning approach, where the model combines SSL with local and global supervision from the pseudo-labels, yielding strong B-scan representations.
Then, a volume feature encoder (VFE) was pretrained using a VLM setup: the model learns to integrate the features from all the B-scans of a volume by predicting a compact representation used by a multimodal large language model (MLLM) to generate the associated clinical report.
The resulting model (B-scan encoder + VFE) can process an arbitrary number of B-scans per volume.

To evaluate the quality of \mname's representations at all OCT levels, we tested it on a wide range of clinically relevant tasks (Fig.~\ref{fig:overview}\sfr{c}): volume-level diagnosis (14 tasks), retrieval (14 tasks), change detection (1 task), B-scan-level diagnosis (23 tasks), and segmentation (11 tasks).
The results on this benchmark (Fig.~\ref{fig:overview}\sfr{d}) show the superior representation learning of \mnames with respect to SOTA FMs for OCT, with significant improvements in all types of downstream tasks.
The code and the weights of our pretrained model, as well as the benchmark, are publicly available for research purposes.

\section{Results}

\begin{figure}[tbp]
    \centering
    \includegraphics[width=\linewidth]{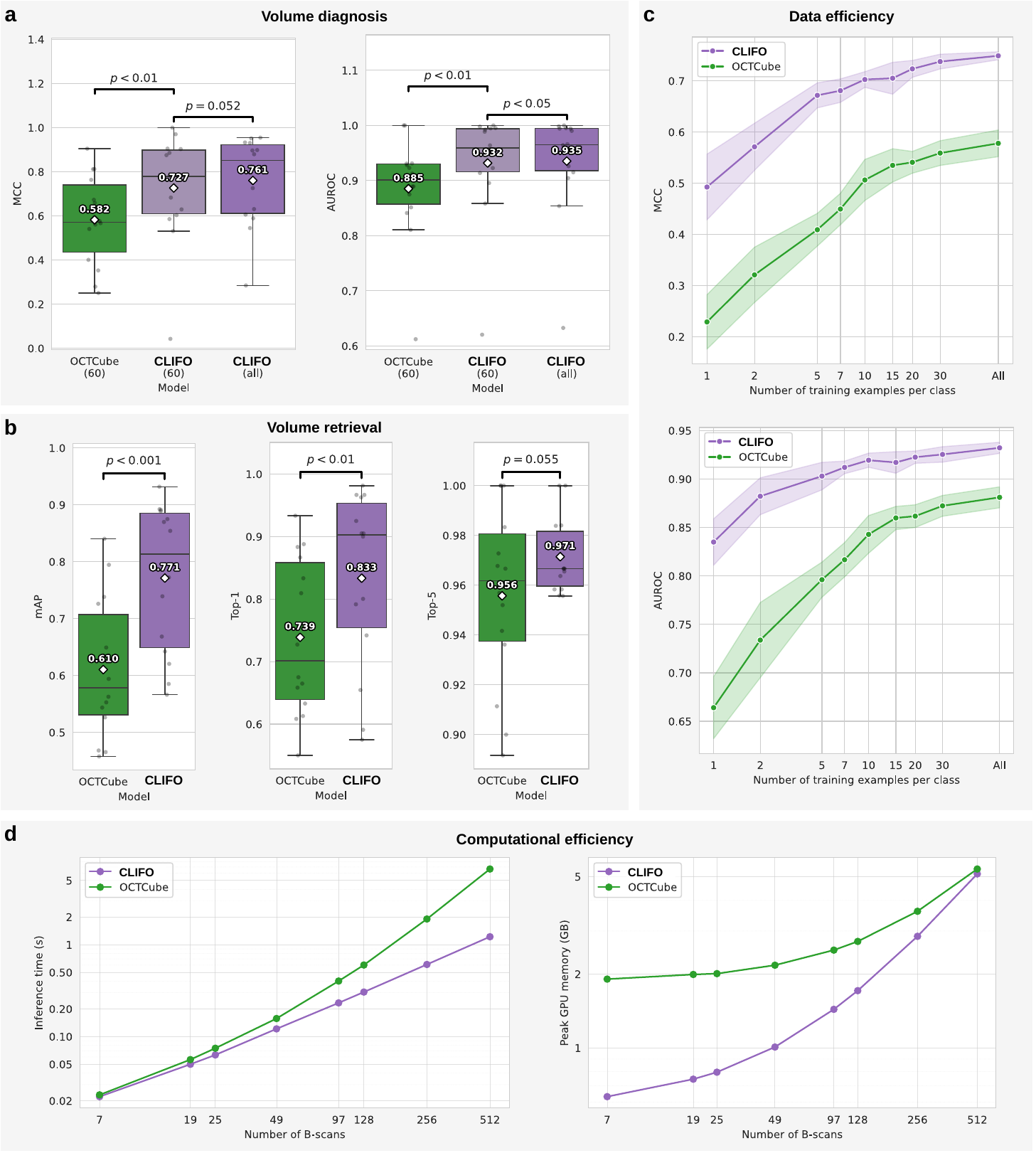}
    \caption{%
        \textbf{Volume-level results.}
        \textbf{a,} Boxplots of the performance of the models on the 14 volume-level diagnosis tasks (7 seeds per task) in terms of MCC and AUROC.
        The $p$-values were computed using a one-sided paired sign-flip randomization test.
        \mnames (60) and \mnames (all) refer to the version of \mnames that uses 60 B-scans and all B-scans, respectively.
        \textbf{b,} Boxplots of the performance of the models on the 14 volume-level retrieval tasks in terms of mean average precision (mAP), top-1, and top-5 retrieval accuracy.
        The same testing procedure as in (\textbf{a}) was used to assess statistical significance.
        In all cases, average performances are shown using white diamonds.
        \textbf{c,} Performance of \mnames and OCTCube on the volume-level diagnosis tasks as a function of the maximum number of labeled samples per class used for training the linear head, in terms of MCC and AUROC.
        The performance for each number of labeled samples was first averaged across all datasets for each seed, and then averaged across seeds.
        The shaded areas represent the standard deviation across seeds.
        The $x$-axis is in logarithmic scale.
        \textbf{d,} Inference time and peak GPU memory usage of \mnames and OCTCube for different numbers of B-scans per volume (axes are in logarithmic scale).
    }%
    \label{fig:3d}
\end{figure}

\subsection{Evaluation overview} %

\mnames was compared against the current SOTA FMs for OCT~\cite{zhou2023retfound,qiu2024visionfm,yu2024urfound,morano2025mirage,liu2026octcube} on volume diagnosis and retrieval, change detection, B-scan diagnosis, and segmentation.
Throughout the evaluation, we used frozen encoders and trained only task-specific heads. %
For diagnosis and change detection, heads are single linear layers, while for segmentation, simple CNN decoders~\cite{morano2025mirage}.
Diagnostic tasks include disease screening (i.e., binary classification of healthy vs. disease presence), staging (i.e., classification of disease severity), and multi-disease diagnosis.
Tasks were derived from 28 public datasets from 11 countries, acquired using 8 different OCT devices, and covering 14 retinal and systemic diseases and conditions (see Supplementary Note~\ref{sec:s:datasets}).
In the main results, we provide the average performance across datasets and seeds for each task type.
Per-dataset results are provided in different tables under Supplementary Note~\ref{sec:s:extended_results}, and referred to in the text.
In the following, we present the results of the five evaluation axes, while the ablation studies are presented in Supplementary Note~\ref{sec:s:ablations}.

\subsection{\mnames advances automated diagnosis of OCT volumes} %

For evaluating volume-level diagnosis, we used 14 tasks, including 2 cross-dataset tasks (where the head is trained on one dataset and evaluated on another) to assess generalization.
We compared \mnames against the only FM that operates natively on 3D OCT volumes: OCTCube~\cite{liu2026octcube}.
While our model was optimized for processing volumes with arbitrary number of B-scans, OCTCube was optimized and evaluated for 60 B-scans per volume.
Thus, for a fair comparison, and to isolate the effect of the number of B-scans, we also evaluated \mnames using this number of B-scans for prediction.

Fig.~\ref{fig:3d}\sfr{a} shows model performance in terms of Matthews correlation coefficient (MCC)~\cite{matthews1975comparison} and area under the receiver operating characteristic curve (AUROC) (full results: Supplementary Table~\ref{tab:s:3d_per_dataset}).
Both versions of \mnames (60 and all B-scans) significantly outperform OCTCube, with MCC values of 0.727 and 0.761 vs. 0.582 and AUROC of 0.932 and 0.935 vs. 0.885.
The performance of \mnames using all B-scans is generally higher,
highlighting the benefits of integrating complete volumetric information.

The largest differences between \mnames and OCTCube are observed in cross-dataset tasks (see Supplementary Table~\ref{tab:s:3d_per_dataset}), where
\mnames (60 B-scans) achieves MCC values of 0.905 and 0.886 vs. 0.353 and 0.280 for OCTCube.
This suggests that \mnames learns more generalizable representations.

\subsection{Volume-level retrieval demonstrates the quality of \mnames representations} %

Using the same 14 datasets, we evaluated \mnames and OCTCube on volume-level retrieval, where the goal is to retrieve volumes clinically similar to a query volume (i.e., belonging to the same disease/condition).
This task is important because it reflects a real clinical use case (retrieval-based lookup), and directly tests whether the representation space is well organized, without the need for training task-specific heads.

\begin{figure}[tbp]
    \centering
    \includegraphics[width=\linewidth]{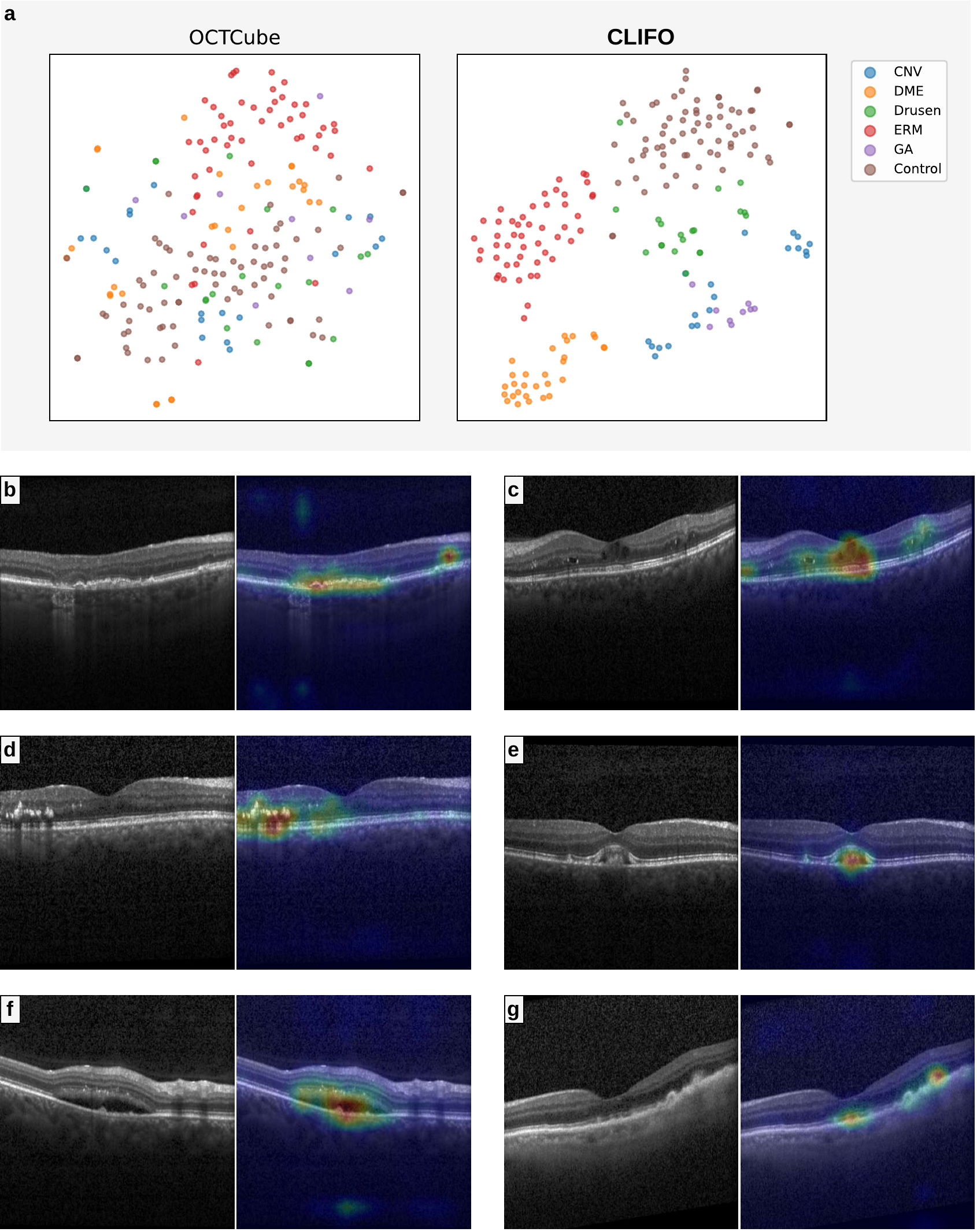}
    \caption{%
        \textbf{Qualitative analysis of \mname's representations in the OCTAVE dataset.}
        \textbf{a,} Feature space visualization of OCTCube and \mnames using t-SNE.
        \textbf{b--g,} Attention maps of the lesion token of \mnames for multiple B-scans presenting different lesions and diseases.
        \textbf{b,} Choroidal neovascularization (CNV) and layer disruption in age-related macular degeneration (AMD).
        \textbf{c,} Intraretinal fluid (IRF) in diabetic macular edema (DME).
        \textbf{d,} Hyperreflective foci in DME.
        \textbf{e,} CNV in AMD.
        \textbf{f,} Subretinal fluid (SRF) in AMD.
        \textbf{g,} Drusen in AMD.
    }%
    \label{fig:qualitative_analysis}
\end{figure}

The results are shown in Fig.~\ref{fig:3d}\sfr{b} in terms of mean average precision (mAP), top-1, and top-5 accuracies (full results: Supplementary Table~\ref{tab:s:retrieval_per_dataset}).
Significant differences are observed in all metrics, and especially for mAP (0.771 vs. 0.610) and top-1 (0.833 vs. 0.739).
The direct analysis of representations using dimensionality reduction (Fig.~\ref{fig:qualitative_analysis}\sfr{a}, full analysis: Supplementary Note~\ref{sec:s:feature_space_analysis}) is consistent with these results, with \mname's representations forming more clearly separated clusters.
As a complementary validation, \mname-generated clinical reports were found to be clinically coherent and predictive of diagnosis (Supplementary Note~\ref{sec:s:report_generation}).

\begin{figure}[tbp]
    \centering
    \includegraphics[width=\linewidth]{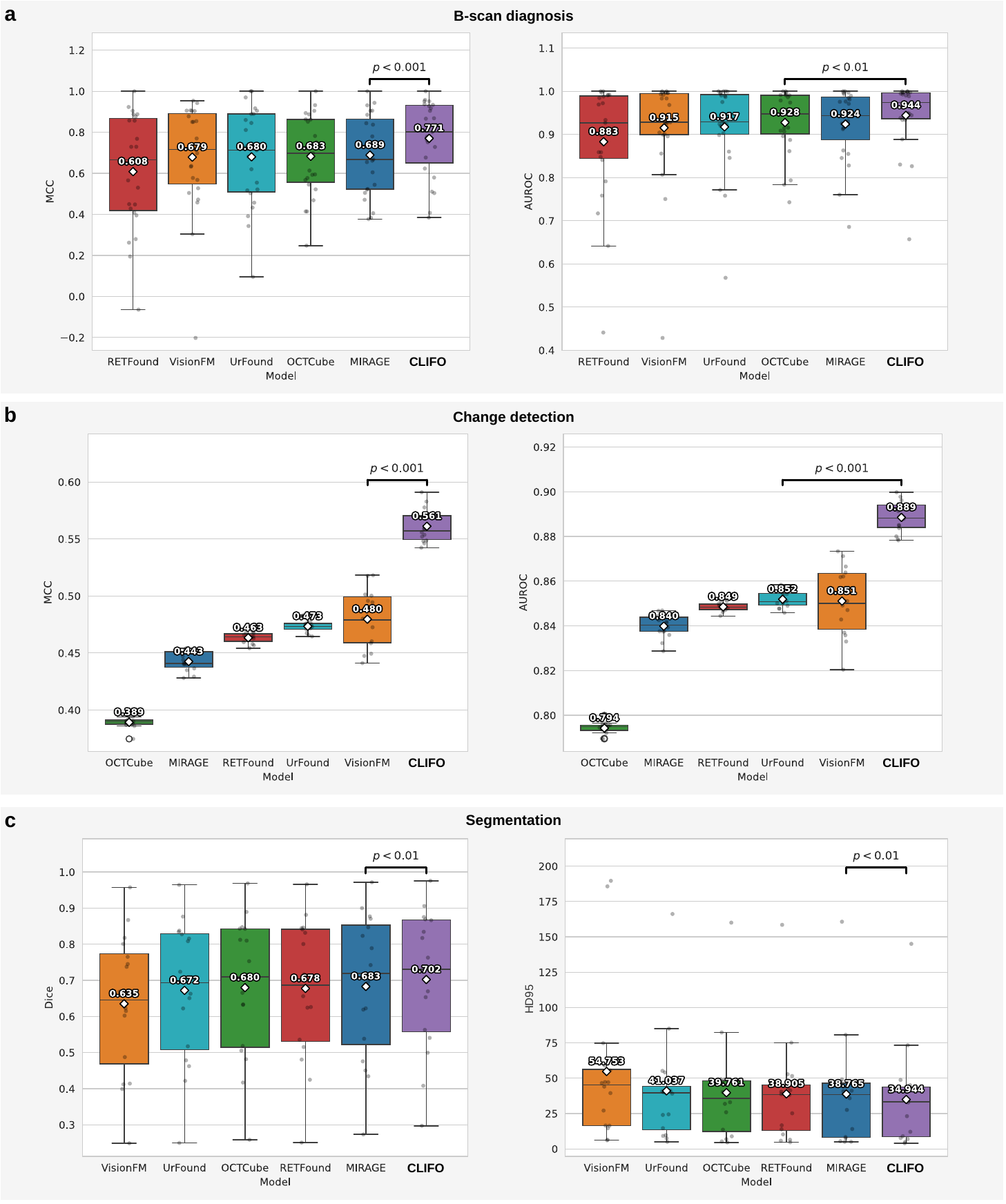}
    \caption{%
        \textbf{B-scan-level results.}
        \textbf{a,} Boxplots of the performance of the different models on the 23 B-scan-level diagnosis tasks (7 seeds per task), in terms of MCC and AUROC.
        \textbf{b,} Boxplots of the performance of the models for change detection (14 seeds), in terms of MCC and AUROC.
        \textbf{c,} Boxplots of the performance of the models on the 11 B-scan-level segmentation tasks (16 structure-specific evaluations, as layers and lesions are evaluated separately), in terms of Dice score and 95\textsuperscript{th} percentile Hausdorff distance (HD95).
        In all cases, the $p$-values were computed using a one-sided paired sign-flip randomization test, with the average performances shown using white diamonds.
    }%
    \label{fig:2d}
\end{figure}

\subsection{\mnames offers improved efficiency for volumetric OCT analysis}

Another important aspect to measure the applicability of a medical FM is efficiency, both in terms of labeled data
and computational resources, as they are typically limited in clinical practice.
For assessing data efficiency, we trained a linear head with different amounts of labeled data per class
for each dataset.
The results are shown in Fig.~\ref{fig:3d}\sfr{c} (full results and analysis: Supplementary Note~\ref{sec:s:efficiency}).
\mnames clearly outperforms OCTCube, especially in low-data regimes.
Notably, it only needs five labeled samples per class to surpass OCTCube with all labeled samples: MCC of 0.672 vs. 0.578 and AUROC of 0.903 vs. 0.881.

Computational cost was measured in terms of inference time and peak GPU memory for different numbers of B-scans (Fig.~\ref{fig:3d}\sfr{d}, full analysis: Supplementary Note~\ref{sec:s:efficiency}) using simulated input volumes.
It is worth noting that while OCTCube was optimized for 60 B-scans, we can still measure the computational cost of its architecture by padding the input and interpolating the positional embeddings.
As shown in the figure, \mnames is substantially faster than OCTCube, with a speedup of 5.5$\times$ at 512 B-scans, as computation time scales linearly for \mnames but polynomially for OCTCube (exponent $\sim$1.3).
Memory usage shows the largest gap at low B-scan counts ($3.0\times$ at 7 B-scans), narrowing at higher counts due to differences in model architecture (see Supplementary Note~\ref{sec:s:efficiency} for further details).

\subsection{\mnames excels at B-scan-level diagnosis} %

While volume-level diagnosis represents the most realistic clinical scenario, most FMs for OCT operate on individual B-scans.
Thus, we also evaluated \mnames on 23 diagnostic tasks at the B-scan level (2 cross-dataset).
We compared against RETFound~\cite{zhou2023retfound}, VisionFM~\cite{qiu2024visionfm}, UrFound~\cite{yu2024urfound}, MIRAGE~\cite{morano2025mirage}, and OCTCube~\cite{liu2026octcube}.

Fig.~\ref{fig:2d}\sfr{a} shows model performance in terms of MCC and AUROC (full results in Supplementary Table~\ref{tab:s:2d_per_dataset}).
\mnames significantly outperforms all existing FMs in all metrics, with an MCC of 0.771 vs. 0.689 and an AUROC of 0.944 vs. 0.928 for the second-best models (MIRAGE and OCTCube, respectively).
Similarly to volume-level diagnosis, largest differences are observed for cross-dataset tasks, where \mnames achieves MCC values of 0.802 and 0.866
and the second-best models, 0.716 and 0.595 (VisionFM and OCTCube, respectively).

Complementing the quantitative results, we also analyzed the attention maps of
\mnames (Fig.~\ref{fig:qualitative_analysis}\sfr{b--g}).
These maps show that the model attends to clinically relevant regions of the B-scan, including areas with lesions and layer disruptions.

\subsection{\mnames advances change detection with foundation models} %

We also evaluated \mnames for change detection, a clinically relevant task involving the detection of meaningful changes between two B-scans of the same patient acquired at different times.
In particular, we used the MARIO dataset (task 1)~\cite{zeghlache2025mario} (focused on AMD), which includes four classes: reduced, stable, worsened, and non-gradable.
We followed a common setup~\cite{zeghlache2025mario}, where each B-scan is processed independently, and the resulting features are fed to a subsequent classification head.

Fig.~\ref{fig:2d}\sfr{b} shows model performance on this task, in terms of MCC and AUROC (complete results: Supplementary Table~\ref{tab:s:chd}).
Significant differences between \mnames and the second-best models are observed in both metrics, with an MCC of 0.561 vs. 0.480 (VisionFM) and an AUROC of 0.889 vs. 0.852 (UrFound).
These large differences suggest that \mnames learns more
meaningful representations, and is less sensitive to clinically irrelevant changes between B-scans, such as acquisition artifacts or registration errors.

\subsection{\mnames improves segmentation of retinal layers and lesions} %

\begin{figure}[tbph]
    \centering
    \includegraphics[width=\linewidth]{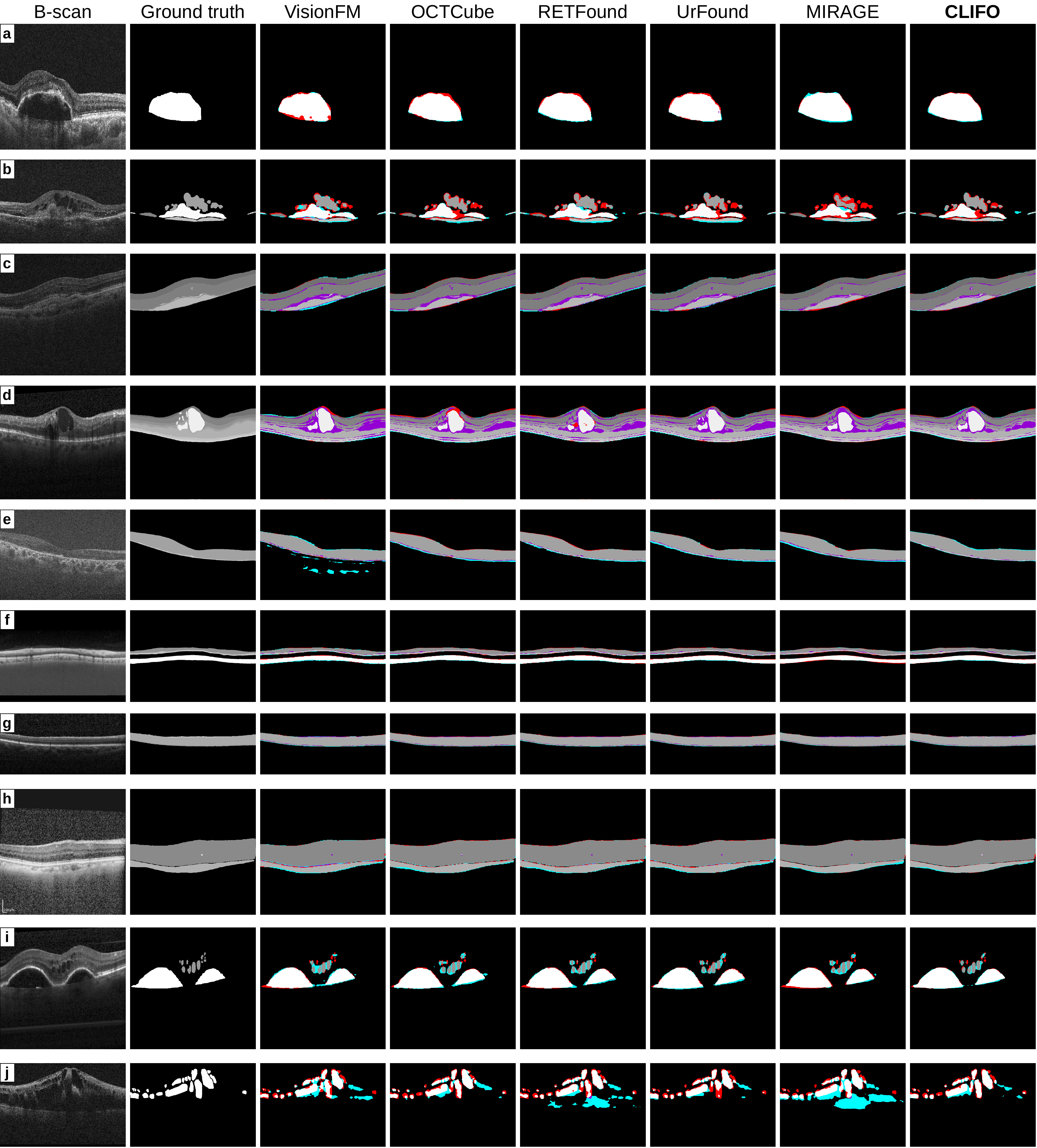}
    \caption{%
        \textbf{Qualitative segmentation results.}
        Segmentation results of the different models on representative B-scans from each dataset:
        \textbf{a,} AMD-DME-3D;
        \textbf{b,} AMD-SD;
        \textbf{c,} AROI;
        \textbf{d,} Duke DME;
        \textbf{e,} Duke iAMD (cross-dataset evaluation, trained on AROI);
        \textbf{f,} GOALS;
        \textbf{g,} OCTAVE;
        \textbf{h,} OIMHS;
        \textbf{i,} RETOUCH;
        \textbf{j,} RVO-ME.
        For each B-scan, we show the original image, the ground truth segmentation, and the predictions of each model.
        Correctly predicted pixels are shown in grayscale (corresponding to the ground truth); false background predictions, in red; false foreground predictions, in cyan; and foreground predictions assigned to the wrong foreground class, in purple.
    }%
    \label{fig:s:seg_qualitative}
\end{figure}

In the previous sections, we assessed \mname's representation quality at two levels: volume and B-scan.
Here, we evaluate it at the local, structure level.
For this end,
we compared \mnames against existing FMs on 11 segmentation tasks (1 cross-dataset), spanning different retinal lesions and layers.
In line with SOTA methods for OCT~\cite{roy2017relaynet,he2021structured,lu2023boundary,tan2024retinal,fazekas2025sdlayernet,fazekas2026sdretinanet}, segmentation was done per B-scan,
and the predictions were aggregated to produce the final volume segmentation.

The results are shown in Fig.~\ref{fig:2d}\sfr{c}
in terms of Dice score and 95\textsuperscript{th} percentile Hausdorff distance (HD95)~\cite{huttenlocher1993comparing} (full results: Supplementary Table~\ref{tab:s:seg_per_dataset}).
\mnames outperforms all existing FMs in both metrics, with significant improvements.
It achieves a Dice score of 0.702, vs. 0.683 for MIRAGE, the next-best model, and an HD95 of 34.944, vs. 38.765 for MIRAGE.
The largest differences are observed in the segmentation of lesions (see Supplementary Table~\ref{tab:s:seg_per_dataset}), which are typically smaller and more difficult to segment than layers.
In line with previous evaluations, \mnames also shows strong performance in the cross-dataset task (layer segmentation), with a Dice of 0.869 and an HD95 of 7.70, significantly better than the state-of-the-art models except MIRAGE, which achieves a Dice of 0.871 and an HD95 of 7.57.
This is likely because MIRAGE also incorporates layer segmentation information for pretraining, and excels at cross-dataset layer segmentation tasks~\cite{morano2025mirage}.
Qualitative segmentation results (Fig.~\ref{fig:s:seg_qualitative}) are consistent with the quantitative results, with \mnames producing more accurate segmentations than the other models, especially for lesions (rows \sfr{a--d} and \sfr{i--j}).

\subsection{\mnames generalizes across task types and diseases} %

\begin{figure}[t]
    \centering
    \includegraphics[width=\linewidth]{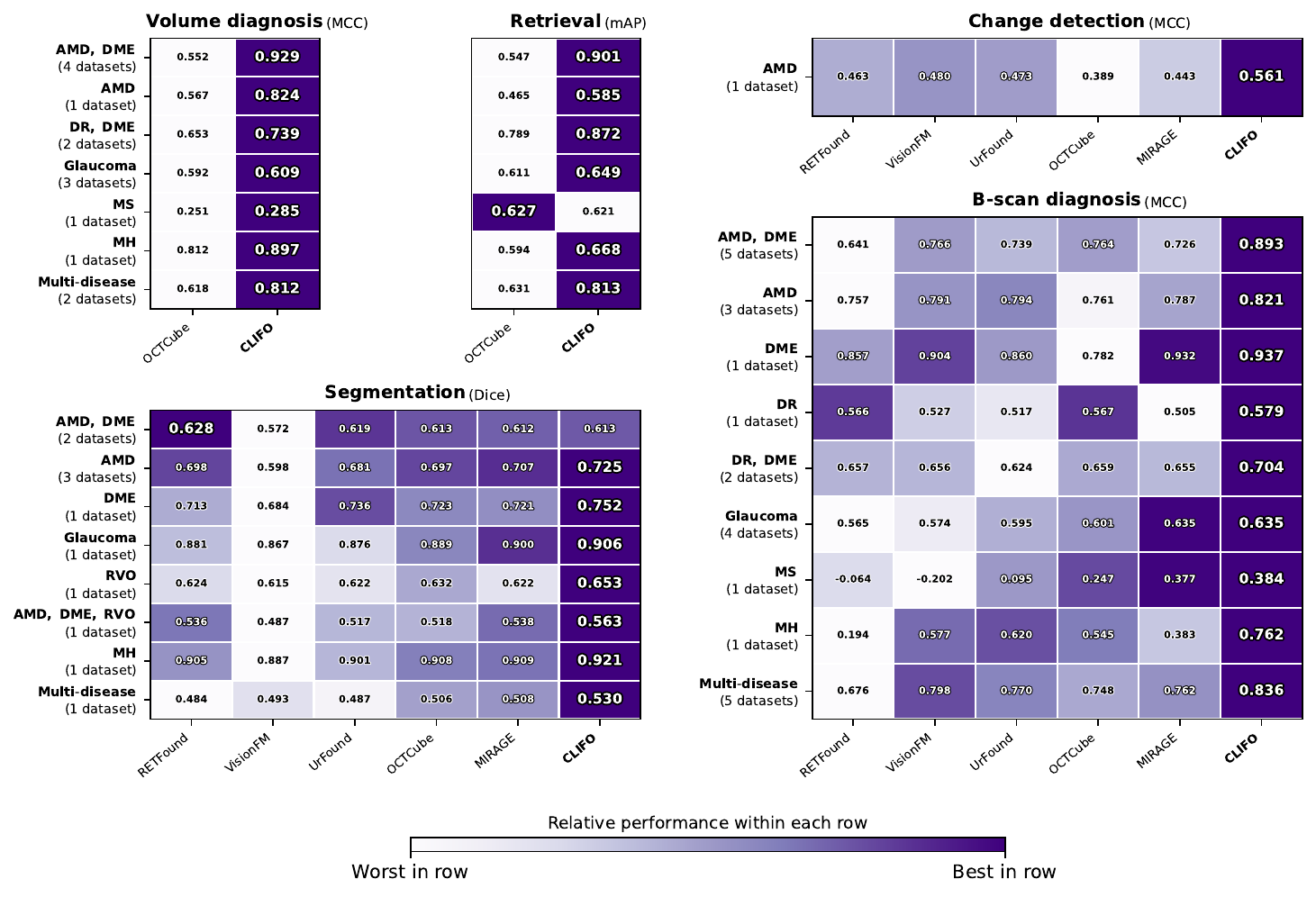}
    \caption{%
        \textbf{Performance overview across all types of tasks and diseases.}
        Heatmaps are organized by task type.
        Each row corresponds to a disease group, and each column, to a model.
        Disease groups were defined based on the diseases represented in the datasets, i.e., for each dataset, the disease group corresponds to the specific disease or combination of diseases covered by its diagnostic labels.
        The color of each cell corresponds to the relative performance of the model for that disease group, with darker colors indicating better performance.
        The values represent the average over all seeds and datasets for each \textit{(task type, disease group)} combination.
        For segmentation tasks with both layer and lesion annotations, the two evaluations are averaged.
    }%
    \label{fig:all_results_per_disease}
\end{figure}

Fig.~\ref{fig:all_results_per_disease} summarizes the performance of all models across task types, grouped by the diseases represented in the datasets.
\mnames performs particularly well for AMD, DME, and MH, while showing comparatively low, though still competitive, performance for MS, likely reflecting the small size of the only available dataset and the subtle nature of retinal changes associated with MS.
Out of the 32 \textit{(task type, disease group)} combinations, \mnames is best in 30 (94\%), with the remaining two decided by margins of at most $0.015$.
This consistent superiority
demonstrates that \mnames learns clinically meaningful representations that generalize across tasks and diseases.

\section{Discussion} %

In this work, we presented \mname, a new foundation model for generalizable OCT image analysis.
\mnames leverages clinically meaningful information in the form of layer and lesion pseudo-labels and clinical reports.
The model was evaluated with frozen weights on a wide range of downstream tasks, including volume-level diagnosis and retrieval, change detection, B-scan-level diagnosis, and segmentation.
The results on this extensive evaluation show that our method yields more clinically meaningful representations than existing FMs for OCT, with superior performance across all types of tasks, representation levels, and diseases.

Most SOTA FMs for OCT~\cite{zhou2023retfound,qiu2024visionfm,liu2026octcube} are based on off-the-shelf SSL methods such as MAE~\cite{he2022mae} and iBOT~\cite{zhou2021ibot}, with no adaptation to the OCT domain.
These methods assume that images are highly redundant, so that any part carries enough information to infer the whole, and that local variations do not alter global representations.
However, this assumption does not hold for OCT, where the information relevant for diagnosis can be very subtle and localized.
This may cause models to partially focus on unimportant or very common, non-discriminative features, learning representations that are not always clinically meaningful.
As an alternative, UrFound~\cite{yu2024urfound} and MIRAGE~\cite{morano2025mirage} proposed to incorporate additional supervision in the form of clinical reports and retinal layer pseudo-labels, respectively.
In this way, models learn more clinically relevant representations.
However, %
these models neglect the 3D nature of OCT and rely on suboptimal pseudo-labels.
Moreover, while OCTCube~\cite{liu2026octcube} exploits volumetric information, it still relies on 3D MAE~\cite{feichtenhofer2022videomae}, is relatively inefficient, and is optimized for fixed-size volumes.

In contrast to existing FMs, we developed \mname, a clinically guided foundation model.
Our two-stage pretraining emulates the way clinicians analyze OCT: first, inspecting each B-scan to identify pathological signs, and then, combining this information to reach a final diagnosis and produce a clinical report.
Specifically, our model learns strong local and global B-scan representations by combining SSL with the prediction of two types of pseudo-labels: segmentation and lesion presence.
Then, it learns to aggregate the representations of an arbitrary number of B-scans into highly semantic volume representations by predicting clinical reports, leveraging a volume feature encoder (VFE) and an off-the-shelf multimodal large language model.

The quality of \mname's representations at all the levels of the OCT data hierarchy (local, B-scan, volume) was evaluated using a diverse set of downstream tasks: volume-level diagnosis and retrieval, change detection, B-scan-level diagnosis, and segmentation.
In all task types, \mnames significantly outperformed previous FMs for OCT, while remaining more efficient (both in terms of labeled data and computational resources) and more flexible (optimized for volumes of arbitrary size) for 3D analysis.
Largest improvements for diagnosis were observed in cross-dataset and low-data scenarios.
Cross-dataset retrieval also showed large gains,
further supporting the superior generalization of \mname.
These results are particularly relevant in ophthalmology, where the diversity of acquisition devices, protocols, and populations can be very high, and labeled data is usually scarce.
Our model also offers significant improvements in change detection, making it a promising backbone for future work on this and other longitudinal tasks, such as disease progression and treatment response prediction.
For segmentation, the largest differences were observed for lesions, which are smaller and more difficult to segment than layers.
The qualitative analysis of \mname's representations further supports the effectiveness of our clinically guided approach.
\mnames shows a clinically meaningful organization of the representation space, with samples with similar disease characteristics grouped together.
Moreover, the attention maps of the lesion token show that our model attends to regions of the B-scans that are indicative of disease, suggesting the identification of clinically relevant features.
These attention maps can also provide insights into the decision-making process of the model, enhancing interpretability and trustworthiness, which are crucial for clinical applications.
Together, these properties make \mnames well suited as a backbone for clinical applications that require accurate, generalizable, and interpretable analysis.

The ablation studies (Supplementary Note~\ref{sec:s:ablations}) showed the adequacy of our design, with significant improvements for segmentation and diagnosis when adding segmentation and lesion presence pseudo-labels, respectively.
Moreover, the VFE showed significant gains over standard feature pooling operations.
The comparison against SSL methods used by existing OCT FMs (iBOT and MAE)
further demonstrated the superiority of our pretraining approach and the benefits of incorporating clinically meaningful information.

Notwithstanding its strong performance across diverse tasks, \mnames also presents some limitations.
First,
our pretraining data comes from a single center and two types of devices.
Incorporating more diverse data
would improve generalization and robustness to other distributions.
Second, our clinical reports are in German, free text, and come from real-world clinical practice, so they are inherently noisy.
For this reason, they were leveraged solely as a supervisory signal for training.
To use the model reliably for downstream applications involving text generation, more comprehensive and standardized reports would be needed~\cite{holland2025retinavlm,li2023llavamed}.
Third, change detection evaluation was limited to one dataset, as no other public datasets are available for this task.
Finally, our pseudo-labeling process relies on a model trained on a specific set of labels.
Although \mnames also incorporates SSL, and shows some ability to generalize beyond these labels, it may learn weaker representations for structures not included in that set.
The use of more comprehensive pseudo-labels, or even anomaly detection methods to highlight pathological regions (not tied to particular labels), could further improve representation learning.

This work also offers opportunities for future research.
For instance, our approach could be effectively extended to other modalities, such as CFP or wide-field imaging (WFI).
Specifically, a pretrained encoder could be used to extract features from the CFP images, and then use the VFE to integrate these features with those from the B-scans.
This setup would exploit both unpaired data (OCT, CFP) for pretraining modality-specialized encoders and paired multimodal data (OCT, CFP, reports) for pretraining the VFE, strengthening both unimodal and inter-modal representation learning.
Finally, the proposed method is not necessarily tied to OCT, and our clinically-guided setup
could be adapted to other modalities, such as computed tomography.

To conclude, we proposed \mname, a new foundation model for generalizable OCT image analysis.
Our evaluations showed the benefits of incorporating clinically relevant information into the pretraining process, with consistent improvements over OCT foundation models and generic SSL approaches across a wide range of tasks.
These results evidence the need to go beyond generic SSL objectives for developing effective OCT foundation models: specifically, toward more clinically aligned pretraining methods that emphasize the subtle features most relevant for diagnosis and prognosis.
Our extensive evaluation framework, fully based on public datasets, offers a reliable way of measuring progress in the field.
By design, it focuses on arguably the most important aspect of a foundation model: representation quality.
To favor reproducibility and further developments, we make our code publicly available (including pretraining and evaluation), as well as the pretrained weights.
We believe that the proposed model represents an important step forward towards the development of general-purpose foundation models for volumetric OCT.

\section{Methods}

\subsection{Overview of \mname} %

The proposed pipeline for training \mnames consists of a data stage 
and two pretraining stages.
In the data stage,
we collected the OCT volumes and the clinical reports.
Then, we generated segmentation pseudo-labels (11 retinal layers and 7 lesions) for each B-scan in the dataset.
For this, a SOTA segmentation model~\cite{fazekas2026sdretinanet} was trained in-house.
Clinical reports were automatically curated by
anonymizing the data and standardizing the text.

\mnames was pretrained on this data using a two-stage approach aimed at learning strong representations at all levels of the OCT data hierarchy: local, B-scan, and volume.
To do so, we integrate the clinically relevant information in the dataset using a combination of SSL, Semi-SL, and VLM.

In the first stage, we pretrain the B-scan encoder using a structure-guided learning approach, where the model combines MAE~\cite{he2022mae} (an SSL method) with dense and global supervision from the pseudo-labels (Semi-SL).
In particular, the model learns to predict, from heavily masked B-scans, the missing patches and their corresponding pseudo-labels.
Additionally, a learnable lesion token is used to aggregate the information of the B-scan and predict the presence of each lesion.
This double supervision from pseudo-labels makes the model learn strong global and local representations of B-scans.

In the second stage, we extend our model to process full OCT volumes.
Specifically, we use a volume feature encoder (VFE) that processes the features of all B-scans in the volume (which are obtained using our pretrained B-scan encoder) and produces a compact representation.
The VFE is trained using a VLM setup, where the VFE features are fed to a frozen multimodal large language model (MLLM) to generate the clinical report associated with the volume.
This forces the VFE to learn highly semantic, clinically aligned representations.
Moreover, during training, volumes of variable number of B-scans are used, so that the model is flexible in this regard.

To evaluate the quality of the representations learned by \mnames at all levels, we tested it on a wide range of clinically relevant tasks: volume diagnosis and retrieval, change detection, B-scan diagnosis, and segmentation.
Throughout the evaluation, we used a frozen encoder and trained only task-specific heads.

In the following, we describe all these components in detail: the pretraining dataset, the pseudo-labeling process, the two-stage pretraining approach, the network architectures, the downstream tasks used for evaluation, the adaptation of the model to those tasks, and the different evaluation procedures.

\subsection{Pretraining dataset}

For pretraining \mname, we built a large-scale dataset of 349\,690 volumes from 45\,490 patients (84\,007 eyes).
The volumes were collected from the Vienna Imaging Biomarker Eye Study (VIBES)~\cite{gerendas2022validation} registry of the Ophthalmology Department of the Medical University of Vienna.
The \textit{post hoc} analysis of the dataset (EK-Nr: 2095/2018) was approved by the Ethics Committee of the same university.
The requirement for informed consent was waived due to the retrospective nature of the study and the de-identification of data, which was performed in accordance with institutional policies.
The work adhered to the tenets of the Declaration of Helsinki and the standards of good scientific practice of the Medical University of Vienna.

For the first pretraining stage (B-scan encoder), we used all the volumes in the dataset.
However, for standardization, the maximum number of B-scans per volume was set to 49, downsampling volumes with more B-scans to this number.
This resulted in 15\,529\,772 B-scans.
For each B-scan, the corresponding segmentation pseudo-labels were generated using a segmentation model trained on an in-house dataset.
The full pseudo-labeling process is described in detail in the following section.

For the second pretraining stage (volume feature encoder), the clinical reports associated with the OCT volumes were extracted from the VIBES registry.
In total, 90\,539 volumes (26\%) had corresponding clinical reports.
The reports were written by ophthalmologists as free-form text, in German, and contain several sections, including patient information, visual acuity, and treatments.
Among these sections, we extracted the information directly associated to the findings in the OCT volume, and discarded irrelevant information, such as dates or anonymous patient identifiers.
Then, the text was normalized using a rule-based text-cleaning pipeline that expanded clinical abbreviations and standardized terminology, correcting for inconsistencies inherent to free-text records.
The resulting reports were randomly split into training and validation sets at the patient level.
After filtering cases with missing information, 77\,628 volumes remained, with a total of 8\,768\,763 B-scans.

In the whole dataset, a wide range of diseases and conditions are represented, such as age-related macular degeneration (AMD), glaucoma, epiretinal membrane (ERM), and diabetic retinopathy (DR).
Most patients (78\%) were adults over 60 years old, with a 59/41 female/male ratio.
The majority of the OCT volumes ($>80\%$) cover the macular region with a field of view (FOV) of $6\times6$ mm, but volumes with other FOVs and centering (e.g., optic nerve head) are also included.
Scans were acquired using Cirrus (65\%) and Spectralis (35\%) devices.
Most common acquisition protocols used 128 B-scans per volume (50\%), followed by 25 (15\%) and 49 (15\%).

\subsection{Pseudo-label generation}

For generating the segmentation pseudo-labels, we trained a state-of-the-art segmentation model, SD-RetinaNet~\cite{fazekas2026sdretinanet}, on an in-house dataset with expert annotations of retinal layers and lesions.
SD-RetinaNet is specifically designed for OCT data, and has shown strong performance in both layer and lesion segmentation tasks.
It incorporates a differentiable topology engine that enforces anatomically plausible segmentations, i.e., segmentations that are compatible with the known anatomy of the retina.

Our in-house dataset comprises 45\,037 B-scans from 1\,105 volumes (764 eyes of 625 patients).
Imaging was performed across three devices: Heidelberg Spectralis (30\,967 B-scans, 68.8\%), Heidelberg Spectralis High-Res (7\,853 B-scans, 17.4\%), and Zeiss Cirrus (6\,217 B-scans, 13.8\%).
The cohort included healthy retinas alongside a broad spectrum of pathologies (e.g., iAMD, GA, nAMD, DME, RVO, and high myopia).

Annotations are characterized by sparsity across multiple dimensions.
Layer boundaries are available for 6\,100 B-scans (13.5\%), while lesion masks exist for 44\,016 B-scans (97.7\%).
Only 5\,102 B-scans contain both. Within an annotated volume, layer delineation is typically restricted to a subset of B-scans (median 20\%). Furthermore, lesion class coverage is incomplete per volume, ranging from 8\,892 B-scans for PED to 29\,826 for IRF, with certain classes annotated exclusively for specific scanner vendors.
Notably, a substantial proportion of lesion-annotated B-scans correspond to negative cases (i.e., empty masks indicating the absence of a specific lesion). To mitigate this severe class imbalance during training, negative cases for lesions were undersampled to 10\%.

Annotations were established through a human-in-the-loop protocol: initial masks were produced by automated segmentation algorithms and subsequently refined by expert graders.
The specific layers segmented were:
retinal nerve fiber layer (RNFL),
ganglion cell layer (GCL),
inner plexiform layer (IPL),
inner nuclear layer (INL),
outer plexiform layer (OPL),
outer nuclear layer + Henle's fiber layer (ONL+HFL),
external limiting membrane (ELM),
inner segment/outer segment -- photoreceptor layer (IS/OS),
retinal pigment epithelium (RPE),
Bruch's membrane (BM),
and choroid.
In addition, the following lesions were segmented:
hyperreflective foci (HRF),
intraretinal fluid (IRF),
subretinal fluid (SRF),
pigment epithelial detachment (PED),
subretinal hyperreflective material (SHRM),
reticular pseudodrusen (RPD),
and outer retinal tubulation (ORT).

\subsection{Pretraining approach} %

\begin{figure}[tbp]
    \centering
    \includegraphics[width=\linewidth]{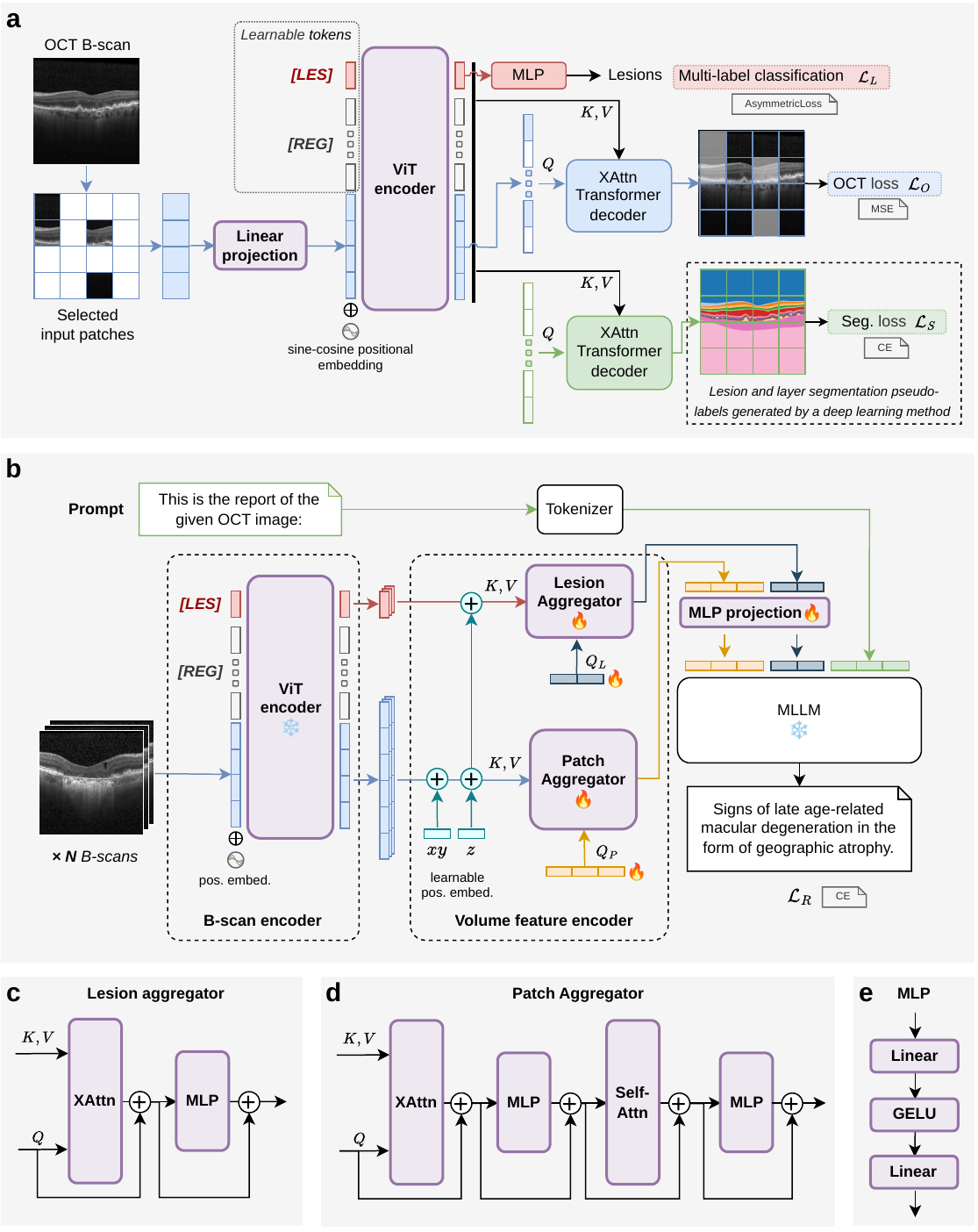}
    \caption{%
        \textbf{\mname's pretraining approach.}
        \textbf{a,} First stage: B-scan encoder pretraining.
        B-scan representations are learned by combining MAE with a structure-guided learning approach, where the model predicts the masked input patches, the segmentation pseudo-labels, and the presence or absence of each lesion in the B-scan.
        \textbf{b,} Second stage: Volume feature encoder pretraining.
        The model learns representations of OCT volumes by integrating the features from all the B-scans into a compact representation, which is used by a frozen multimodal large language model (MLLM) to predict the associated clinical report.
        \textbf{c,} Lesion Aggregator.
        \textbf{d,} Patch Aggregator.
        \textbf{e,} MLP.
        The pre-normalization (LayerNorm) operations applied before each attention and feed-forward blocks are omitted from the diagram for clarity.
    }%
    \label{fig:stages}
\end{figure}

The overall pretraining approach of \mnames is depicted in Fig.~\ref{fig:stages}.
Our model is pretrained in two stages, the first one (Fig.~\ref{fig:stages}\sfr{a}) focusing on individual B-scans, and the second (Fig.~\ref{fig:stages}\sfr{b}), on full OCT volumes.
Together, the two pretraining stages incorporate clinically meaningful information into the pretraining objectives at each level of the OCT data hierarchy: segmentation pseudo-labels (local), lesion-presence pseudo-labels (B-scan), and clinical reports (volume).
In this way, the model is encouraged to learn strong representations for local tasks such as segmentation, B-scan-level tasks such as diagnosis and change detection, and volume-level tasks such as diagnosis and retrieval.

\subsection{First stage: B-scan encoder pretraining} %

The first stage, shown in Fig.~\ref{fig:stages}\sfr{a}, aims to pretrain the 2D B-scan encoder.
We propose to do this by combining masked image modeling with a structure-guided learning approach, where the model learns to predict masked input patches of the B-scan as well as the corresponding (i) segmentation pseudo-labels for lesions and layers and (ii) the presence/absence of each lesion.
This latter information is derived dynamically from the segmentation pseudo-labels.

The specific architecture of the B-scan encoder is based on a ViT~\cite{dosovitskiy2021image} model and MAE~\cite{he2022mae}.
The overall process for a single input is as follows.
First, the B-scan is divided into non-overlapping patches, which are then randomly masked.
The non-masked patches, along with learnable register tokens \texttt{[REG]}~\cite{darcet2024vision} and a lesion presence token \texttt{[LES]} are fed to the ViT encoder, which outputs the corresponding features.

The \texttt{[LES]} token is used to predict, using an MLP head, the presence/absence of each lesion in the B-scan.
A multi-label classification loss is used for this prediction.
Specifically, we use Asymmetric Loss~\cite{ridnik2021asymmetric}, which is a variant of Binary Cross-Entropy that is particularly suited for imbalanced multi-label problems.
This loss applies separate focusing parameters $\gamma_+$ and $\gamma_-$ to positive and negative samples, respectively, and introduces a probability margin $m$ that shifts and clips the predicted probability for negative samples (effectively discarding very easy negatives).
Formally, the loss can be defined as:
\begin{equation}
    \mathcal{L}_{L} = -\frac{1}{C}\sum_{c=1}^{C} (1-p_{t,c})^{\gamma_c}\Big[y_c\log(\hat{p}_c) + (1-y_c)\log(1-\hat{p}_{c,m})\Big],
\end{equation}
where $C$ is the number of classes, $y_c$ is the ground-truth label for class $c$, $\hat{p}_c = \sigma(x_c)$ is the predicted probability, $\hat{p}_{c,m} = \max(\hat{p}_c - m, 0)$ is the margin-shifted probability, $p_{t,c} = \hat{p}_c y_c + (1-\hat{p}_{c,m})(1-y_c)$, and $\gamma_c = \gamma_+ y_c + \gamma_-(1-y_c)$.

Patch features, together with learnable \texttt{[MASK]} tokens (in Fig.~\ref{fig:stages}, in white), are fed to a lightweight Transformer decoder with cross-attention (XAttn).
These tokens represent the queries (Q) of the XAttn decoder, while all the other tokens act as keys (K) and values (V).
This decoder outputs the predicted B-scan patches.
Following MAE~\cite{he2022mae}, we compute the reconstruction loss as the mean squared error between the predicted and the original pixel intensities, but only for the masked pixels, so that
\begin{equation}
    \mathcal{L}_{O} = \frac{1}{|\mathcal{M}|} \sum_{p \in \mathcal{M}} (\hat{x}_p - x_p)^2,
\end{equation}
where $\mathcal{M}$ is the set of masked pixels, $x_p$ is the original pixel intensity, and $\hat{x}_p$ is the predicted pixel intensity.

Finally, for predicting the segmentation pseudo-labels, another XAttn-based decoder is used.
Here, K and V are the same as for the patch decoder, while Q are all learnable \texttt{[MASK]} tokens.
As segmentation loss, we use the Cross-Entropy between the predicted and the ground-truth segmentation pseudo-labels.
In total, we have 19 classes, one for the background, 11 for the retinal layers, and 7 for the lesions.
This loss is defined as:
\begin{equation}
    \mathcal{L}_{S} = -\frac{1}{|\mathcal{M}|} \sum_{p \in \mathcal{M}} \sum_{c=1}^{19} y_{p,c} \log(\hat{y}_{p,c}),
\end{equation}
where $\mathcal{M}$ is the set of masked pixels, $y_{p,c}$ is the one-hot ground-truth label for class $c$ at pixel $p$, and $\hat{y}_{p,c}$ is the predicted probability for class $c$ at pixel $p$.

The total loss function for the first stage of the pretraining is a weighted sum of these three losses: the lesion presence loss ($\mathcal{L}_{L}$), the OCT reconstruction loss ($\mathcal{L}_{O}$), and the segmentation loss ($\mathcal{L}_{S}$):
\begin{equation}
    \mathcal{L}_{total} =  \lambda_{L} \mathcal{L}_{L} + \lambda_{O} \mathcal{L}_{O} + \lambda_{S} \mathcal{L}_{S},
\end{equation}
where
$\lambda_{L}$, $\lambda_{O}$, and $\lambda_{S}$ are the weights for each loss.

\subsection{Second stage: Volume feature encoder pretraining} %

The aim of this second stage, shown in Fig.~\ref{fig:stages}\sfr{b}, is to pretrain a volume feature encoder (VFE) that integrates the features from all the B-scans of a volume into a single, global representation.
For this, we leverage the clinical reports associated with some of the volumes in our dataset.
We do this in a VLM setup where the volume features from the VFE, together with a prompt, are fed to a frozen MLLM~\cite{alayrac2022flamingo,qwen35blog} that generates the corresponding clinical report.
In this way, the features at the output of the VFE should be semantically aligned with the clinical report, which serves as a strong supervision signal.

The specific process for a single volume is as follows.
First, all the B-scans of the volume are processed in parallel as a batch of individual B-scans using the pretrained B-scan encoder from the first stage, which is frozen.
Then, the B-scan features (including both the patch tokens and the \texttt{[LES]} tokens) are summed with learnable positional tokens.
For the patch tokens, we use both spatial ($xy$) and slice ($z$) positional embeddings, while for the \texttt{[LES]} tokens, we use only slice positional embeddings.
The resulting features are then fed to different branches of the VFE.

The whole sequence of lesion features (\texttt{[LES]} tokens) are fed to a lesion aggregator (Fig.~\ref{fig:stages}\sfr{c}), which compresses them into only two tokens $Q_L$.
The lesion aggregator uses a single cross-attention layer followed by an MLP.
Similarly, the sequence of patch tokens from the volume is fed to a patch aggregator, which compresses them into a fixed-length sequence of 16 tokens.
The specific architecture of this module is shown in Fig.~\ref{fig:stages}\sfr{d}.
The module uses 16 learnable vectors that are used as queries ($Q_P$) in a cross-attention (XAttn) layer, where the patch tokens are used as keys ($K$) and values ($V$).
This layer is followed by an MLP.
Then, a self-attention layer is applied to the output of the MLP, followed by another two-layer MLP with the same structure.
The output is a fixed-size set of $Q_P$ query vectors (regardless of the number of B-scans in the input volume) providing a compact representation of the patch-level information for the whole volume.
Both aggregator blocks use residual connections and Layer Normalization, following the standard Transformer architecture~\cite{vaswani2017attention}.
All MLP modules in this stage have two layers with GELU activation in between (Fig.~\ref{fig:stages}\sfr{e}).

The outputs of the patch and lesion aggregators are then concatenated together so that $Q=[Q_L,Q_P]$ and projected via an MLP (two layers, GELU activation) to the embedding dimension of the MLLM.
The projected features are prepended with the tokens from a fixed prompt (``Augen-OCT Befundbericht: '', meaning ``Ophthalmic OCT report: '' in German) and fed to the MLLM, which autoregressively generates the clinical report.
For training, we use the weighted Cross-Entropy loss between the predicted and the ground-truth tokens of the report.
To mitigate the effect of vocabulary imbalance, weights are computed based on the frequency of each token in the training set.
Formally, the loss for the second pretraining stage can be defined as:
\begin{equation}
    \mathcal{L}_{R} = -\frac{1}{|\mathcal{T}|} \sum_{t \in \mathcal{T}} w_t \log \hat{p}(y_t \mid y_{<t}, \mathbf{v}),
\end{equation}
where $\mathcal{T}$ is the set of non-padding token positions in the report, $y_t$ is the ground-truth token at position $t$, $y_{<t}$ denotes all preceding ground-truth tokens, $\mathbf{v}$ is the projected volume representation fed to the MLLM, $\hat{p}(y_t \mid y_{<t}, \mathbf{v})$ is the predicted probability of the ground-truth token under the frozen MLLM, and $w_t$ is a per-token weight, computed as the inverse log-frequency of the token in the training corpus.
Specifically, the weight for each token $t$ is computed as:
\begin{equation}
    w_t = \text{clip}\left(\frac{1}{\log(1 + n_t)} \Big/ \bar{w}, 0.1, 5.0\right),
\end{equation}
where $n_t$ is the number of times the word corresponding to $y_t$ appears across the training corpus, and $\bar{w}$ is the average of $1/\log(1+n_t)$ across the vocabulary, so weights are rescaled to unit mean.

\subsection{Downstream datasets}

For the evaluation of the models, only publicly available datasets were used, ensuring reproducibility and fair comparison.
These datasets, listed in the following paragraphs, come from clinics in 11 different countries (3 continents): Austria, Bangladesh, China, Croatia, France, India, Iran, Netherlands, Mexico, Russia, and USA.
Overall, they contain scans from both healthy eyes and eyes with signs of one or more retinal diseases and conditions, including glaucoma, age-related macular degeneration (AMD), choroidal neovascularization (CNV), geographic atrophy (GA), macular hole (MH), retinal vein occlusion (RVO), diabetic macular edema (DME), central serous retinopathy (CSR), epiretinal membrane (ERM), multiple sclerosis (MS), and polypoidal choroidal vasculopathy (PCV).
The scans were acquired using a diverse set of OCT devices, such as Spectralis (Heidelberg Engineering, Heidelberg, Germany), Cirrus (Carl Zeiss Meditec, Dublin, USA), Triton (Topcon, Tokyo, Japan), RTVue XR (Optovue, Fremont, USA), and Bioptigen (Leica Microsystems, Wetzlar, Germany).
Thus, the evaluation of the models not only provides a comprehensive assessment of their performance on a wide range of clinically relevant tasks, but also of their generalization ability to different acquisition devices, protocols, populations, and diseases.
When a train/val/test split from the original paper or from the MIRAGE benchmark~\cite{morano2025mirage} was not available, we used a random split at the patient level.
A more detailed description of the datasets is provided in Supplementary Note~\ref{sec:s:datasets}.

\paragraph{Diagnosis and retrieval.}
For volume-level classification and retrieval, we collected datasets that include full OCT volumes and corresponding disease or lesion labels.
These datasets include:
AMD-DME-3D~\cite{huang2026amddme3d},
BanglaOCT2025~\cite{banglaoct2025},
Duke-Srinivasan~\cite{srinivasan2014fully},
GAMMA~\cite{wu2023gamma},
Harvard Glaucoma~\cite{luo2023harvard},
M3Ret~\cite{liu2025m3ret},
NEH~\cite{rasti2017nooreyehospital},
OCT-MD-MS~\cite{he2019octmdms},
OCTA-500~\cite{li2024octa500},
OCTAVE~\cite{kermany2025octave},
OIMHS~\cite{ye2023oimhs},
OLIVES (baseline scans)~\cite{prabhushankar2022olives},
POAGD~\cite{maetschke2019poagd},
and UMN~\cite{rashno2018umn}.
As done in the literature~\cite{zhou2023retfound,morano2025mirage}, these datasets were also used for B-scan-level diagnosis by selecting the central B-scan of each volume.
In addition, for this task, we also collected datasets containing single B-scans:
Duke-iAMD~\cite{farsiu2014dukeiamd},
GOALS~\cite{fang2022goals},
Kermany~\cite{kermany2018dataset},
MMC AMD~\cite{wang2022mmcamd},
OAEFD~\cite{hughescano2022oaefd},
OCT-C8~\cite{naren2021c8},
OCTDL~\cite{kulyabin2024octdl},
and OCTID~\cite{gholami2020octid}.
Given our linear evaluation, the vast training sets of some datasets were not necessary for the effective training of the heads, so we discarded them and used only the validation and test sets, splitting the validation set into training/validation with a 60/40 ratio.
This was the case for Kermany~\cite{kermany2018identifying} (originally, 61\,284 training images) and C8~\cite{naren2021c8} (18\,400).

\paragraph{Change detection.}
For this task, we used the only publicly available dataset for OCT: MARIO (task 1)~\cite{zeghlache2025mario}.
This dataset contains pairs of B-scans from the same eye at different time points, and a label indicating whether there was a clinically meaningful change in the disease status between the two time points.

\paragraph{Segmentation.}

Some of the datasets used for B-scan and OCT volume diagnosis also include segmentation annotations, so we also used them for this evaluation.
In addition, other datasets specifically designed for this task were also collected.
The full list of datasets used for segmentation is as follows:
AMD-DME-3D~\cite{huang2026amddme3d},
AMD-SD~\cite{hu2024amdsd},
AROI~\cite{melinscak2021aroi},
Duke DME~\cite{chiu2015dukedme},
Duke iAMD~\cite{farsiu2014dukeiamd},
GOALS~\cite{fang2022goals},
OCTAVE~\cite{kermany2025octave},
OIMHS~\cite{ye2023oimhs},
RETOUCH~\cite{bogunovic2019retouch},
RVO-ME~\cite{xiong2026rvome},
and UMN~\cite{rashno2018umn}.

\subsection{Adapting \mnames and other FMs to downstream tasks} %

\begin{figure}[tbp]
    \centering
    \includegraphics[width=\linewidth]{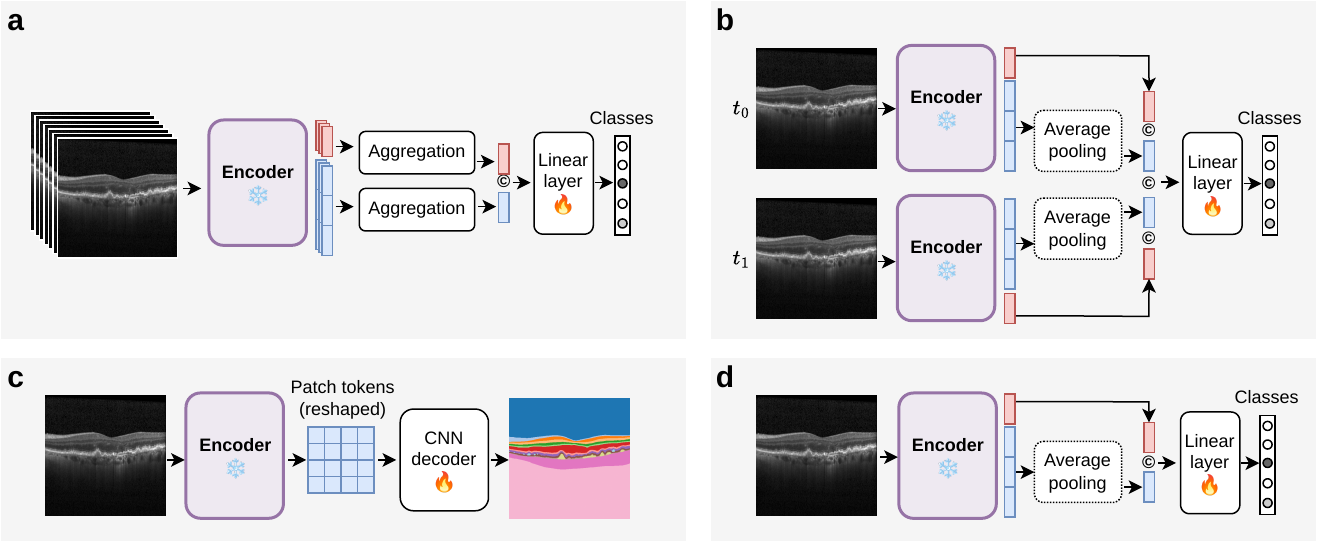}
    \caption{%
        \textbf{Overview of the different setups for the downstream tasks.}
        \textbf{a,} Volume-level diagnosis.
        \textbf{b,} Change detection.
        \textbf{c,} B-scan-level segmentation.
        \textbf{d,} B-scan-level diagnosis.
        Red boxes depict global representations (i.e., \texttt{[CLS]} or \texttt{[LES]} tokens), and blue boxes, patch-level representations.
        For models that lack global representations, only the patch tokens are used.
    }%
    \label{fig:downstream}
\end{figure}

Regardless of the downstream task, the pretrained encoders were kept frozen, and only simple heads were trained on top to map the features to the corresponding output space.
This was done in order to assess the quality of the raw features learned by the FMs.
For a fair comparison, the same setups were used for all the FMs evaluated in this study.
An overview of the specific configurations involving trainable heads (volume-level diagnosis, change detection, segmentation and B-scan-level diagnosis) are shown in Fig.~\ref{fig:downstream}, and described in detail in the following paragraphs.

\paragraph{OCT volume diagnosis.}
Only two of the FMs evaluated in this study are natively designed to operate on 3D OCT volumes: \mnames and OCTCube~\cite{liu2026octcube}.
A single linear layer is trained on top of aggregated features to predict the volume-level diagnosis (Fig.~\ref{fig:downstream}\sfr{a}).
The aggregation strategies used by the two models are different.
OCTCube produces volumetric patch representations by doing average pooling over all patch feature tokens.
Following Fecso et al.~\cite{fecso2025retfiner}, this pooled token is then concatenated with the \texttt{[CLS]} token before the linear layer.
Preliminary experiments showed improved performance when using this concatenation.
\mnames uses the VFE to aggregate all the B-scan features and obtain a single volume representation of 18 tokens (16 for the patch tokens and 2 for the lesion tokens).
While these 18 tokens could be used for the linear classification, we pool them into only two tokens for a fair comparison with OCTCube.
In particular, we average separately the 16 patch tokens and the 2 \texttt{[LES]} tokens.
Thus, both models feed the same number of tokens to the linear layer for volume-level diagnosis: one associated with the patch features and another associated with the global features (\texttt{[CLS]} for OCTCube and \texttt{[LES]} for \mname).

\paragraph{B-scan change detection.}
For change detection (Fig.~\ref{fig:downstream}\sfr{b}), we followed a common approach in the literature~\cite{zeghlache2025mario}, where the features of the two B-scans are concatenated and then processed to predict the change class.
In our case, to better assess the quality of the features and to avoid introducing additional parameters, we used a simple linear layer on top of the concatenated features.
The pooling operations used to obtain the features from the two B-scans were the same as those used for diagnosis.

\paragraph{B-scan segmentation.}
For segmentation (Fig.~\ref{fig:downstream}\sfr{c}), a shallow decoder was trained after the encoder, using all tokens corresponding to patch features as input.
We followed the same decoder architecture as MIRAGE~\cite{morano2025mirage}, consisting of 4 ConvNeXt blocks followed by an upsampling operation.
This decoder was shown to produce accurate segmentation results, effectively leveraging the pretrained features, while remaining lightweight relative to the encoder~\cite{morano2025mirage}.
In contrast, for the ablation studies, we used a single linear layer as the decoder, since we were only interested in relative performance and this choice is more efficient.
In both cases, the patch features are reshaped into a 2D grid before the decoder.

\paragraph{B-scan diagnosis.}
For diagnosis (Fig.~\ref{fig:downstream}\sfr{d}), a single linear layer was trained on top of the frozen, pooled features.
For our model, as well as for the SOTA models for which this was possible (i.e., those that provide a global representation of the B-scan or volume), we used the pooling strategy proposed by Fecso et al.~\cite{fecso2025retfiner}, which consists of a concatenation of the global average pooling of the patch features and the global representation token.
This was done for \mnames (using the \texttt{[LES]} token), VisionFM~\cite{qiu2024visionfm} (\texttt{[CLS]}), UrFound~\cite{yu2024urfound} (\texttt{[CLS]}), and OCTCube~\cite{liu2026octcube} (\texttt{[CLS]}).
For the models that do not provide a global representation (RETFound~\cite{zhou2023retfound} and MIRAGE~\cite{morano2025mirage}), we used solely the average pooling of the patch features, as done in the original papers.

\subsection{Evaluation procedures}

\paragraph{Volume diagnosis, change detection, and B-scan diagnosis.}

For training the linear heads for volume diagnosis, change detection, and B-scan diagnosis, we used the Cross-Entropy loss weighted by the inverse of the class frequencies in the training set.
As evaluation metrics, given the class imbalance present in most of the datasets, we used the Matthews correlation coefficient (MCC)~\cite{matthews1975comparison} as our main evaluation metric~\cite{Gorodkin2004,Jurman2012}.
In addition, we report the area under the receiver operating characteristic curve (AUROC), balanced accuracy (BAcc), and average precision (AP).
For each dataset, we trained 7 versions of the head with different random seeds.
For change detection, given the availability of a single dataset, 14 seeds were used.
Across datasets, statistical significance was assessed with a one-sided paired sign-flip randomization test~\cite{lehmann2005testing} on per-dataset means, treating datasets as the unit of analysis.
Within each dataset, the same test was applied over the training seeds.

\paragraph{Retrieval.}
Retrieval consists of finding the most similar samples to a given query sample in a database.
In our case, we did this for each of the volume-level diagnostic tasks.
The whole process was performed in the feature space of the pretrained FMs, so that all samples (database and queries) are features extracted by the frozen pretrained encoders.
The overall setup for a single dataset is as follows.
As database, we used the features of the training set; and as queries, the features of the validation and test sets.
All of them were normalized using L2 normalization.
Then, the full cosine similarity matrix between the queries and the database samples was computed.
For each query, the top $k$ most similar samples were retrieved in descending order of similarity.
A retrieval was considered correct if the retrieved sample had the same diagnostic label as the query.
As metrics, we used top-1 and top-5 accuracies, which correspond to the percentage of queries for which at least one of the top-$k$ retrieved samples was correct.
In addition, we computed the mean average precision (mAP).
This was done by ranking the whole database by similarity for each query, and computing average precision as the mean of precision-at-k evaluated at each rank where a same-label sample was retrieved.
mAP is the average of these values for all queries.
Since the retrieval process is deterministic, only one result is obtained for each dataset.
For assessing statistical significance across datasets, we used a one-sided paired randomization (sign-flip) test comparing the best and second-best models.

\paragraph{Direct feature analysis.}

In addition to volume retrieval, we analyzed the learned representations of the 3D FMs, OCTCube and \mname, by using dimensionality reduction techniques~\cite{vandermaaten2008visualizing}.
The method was straightforward: we used t-SNE to project the high-dimensional features extracted for all the samples of a given dataset into a 2D space, and then visualized the resulting 2D embeddings, color-coded by class, using a scatter plot.
\mname's representations were further evaluated using a class centroid similarity analysis (results in Supplementary Note~\ref{sec:s:feature_space_analysis}).
In particular, we took each class and computed the mean feature vector (centroid) across all samples of that class.
Then, we calculated the pairwise cosine similarity between all class centroids.
This provides a coarse quantitative measure, in the form of a similarity matrix, of how distinct or overlapping different classes are in the raw feature space.

\paragraph{Segmentation.}

For training the segmentation decoder, we used a loss combining Cross-entropy and Generalized Dice loss, a common choice for segmentation tasks~\cite{isensee2021nnunet}.
For evaluation, we used the Dice score~\cite{dice1945measures} as our main metric, followed by the 95\textsuperscript{th} percentile of the Hausdorff distance (HD95)~\cite{huttenlocher1993comparing}.
These two metrics are commonly used in the medical image segmentation literature~\cite{menze2015brats,bogunovic2019retouch,antonelli2022medical,morano2023self,morano2024deep,ma2024segment,podobnik2024hdilemma,morano2025mirage}.
For computing the average Dice, we followed nnU-Net~\cite{isensee2020nnunet}, ignoring cases where both the ground-truth and predicted masks were empty, and setting the Dice to 0 for cases where one of them was empty and the other was not.
Due to the heterogeneity of the datasets and the common lack of spacing information, we followed previous work~\cite{morano2025mirage} and computed HD95 in pixels for each B-scan.
The final, volume-level HD95 is computed by averaging the results across all B-scans.
As HD95 is undefined when one of the masks is empty~\cite{maierhein2024metrics}, we computed it only for cases where both masks were present.
Background pixels were excluded from the computation of both metrics.
As done for the other tasks, we trained 7 versions of the decoder with different random seeds for each dataset.
For statistical significance, we used a one-sided paired randomization (sign-flip) test to compare the best and second-best models across the 16 structure-specific evaluations from all datasets.
Following MIRAGE~\cite{morano2025mirage}, for tasks with both layer and lesion annotations, a single decoder was trained jointly for both, but layers and lesions were evaluated separately to avoid mixing structures with very different characteristics.
Average performance was then computed across the resulting 16 structure-specific evaluations.

\paragraph{Report generation.}

As a complement to the previous evaluations, we quantitatively evaluated report generation (results in Supplementary Note~\ref{sec:s:report_generation}).
The idea was to measure the quality of the reports generated by the MLLM (which takes the features extracted by the VFE as input) as an estimate of the quality of the learned volume representations.
For this, we used a held-out validation set of 1\,658 volumes with associated clinical reports.
This setup has some limitations, as the accuracy of the reports is also dependent on the MLLM, which is frozen and not fine-tuned in our pipeline.
However, it still provides useful information about the effectiveness of the VLM setup.
The evaluation was performed using the BLEU-4~\cite{papineni2002bleu} and ROUGE-L~\cite{lin2004rouge} metrics, which are commonly used in the natural language processing literature.
In addition, inspired by RadGraph~\cite{jain2021radgraph}, we also implemented a rule-based information extraction pipeline to extract clinically relevant information from the generated reports and compare it with the ground-truth reports.
Specifically, we extracted triplets of the form \textit{(finding, relation, location)}.
For example, for the sentence, ``Subretinal fluid present, signs of epiretinal membrane.'', the extracted triplets would be \textit{(fluid, located\_at, subretinal)} and \textit{(ERM, exists, present)}.
These triplets were then evaluated using the F1-score, computed as twice the number of triplets present in both the generated and ground-truth reports, divided by the sum of the number of triplets in each:
\begin{equation}
    F_1 = \frac{2 \left| \mathcal{T}_{\text{gen}} \cap \mathcal{T}_{\text{gt}} \right|}{\left| \mathcal{T}_{\text{gen}} \right| + \left| \mathcal{T}_{\text{gt}} \right|},
\end{equation}
where $\mathcal{T}_{\text{gen}}$ and $\mathcal{T}_{\text{gt}}$ denote the sets of triplets extracted from the generated and ground-truth reports, respectively.
The average of the BLEU-4, ROUGE-L, and Triplet-F1 scores were computed for all samples in the validation set.

\subsection{Implementation details}

\paragraph{\mname: B-scan encoder pretraining}
Our model is based on a ViT-B/32~\cite{dosovitskiy2021image} architecture, with 12 layers, 768 hidden dimensions, and 12 attention heads.
For efficient training, we used mixed precision (FP16) throughout.
Image size was set to $512\times512$ pixels.
For improved efficiency, FlashAttention~\cite{dao2022flashattention} was used for the attention layers.
As optimizer, we used AdamW~\cite{loshchilov2018decoupled} with base learning rate $10^{-4}$, $\beta_1=0.9$, $\beta_2=0.95$, and weight decay $0.05$.
Weights were initialized using the ViT-B/32 model from MIRAGE~\cite{morano2025mirage}.
Gradient clipping was applied with a maximum norm of $5.0$.
A cosine learning rate scheduler was used, with linear warmup with learning rate of $10^{-6}$ for the first 10 epochs, and cosine decay to the minimum learning rate $0$.
Epochs are measured by patients, not by B-scans or volumes.
In every epoch, 100 B-scans per patient are used, which are randomly selected.
We train for a total of 100 epochs.
The final model is selected based on the linear probing performance on an internal validation dataset, 9C~\cite{oghbaie2024vlfatrollout}, which contains volumes associated to 9 different diagnostic labels.
Stable results were observed from the fifth epoch onwards.
Two Nvidia A100 GPUs were used for training, with a batch size of 1024 per GPU.
For the Asymmetric loss, we used the default values proposed in the original paper~\cite{ridnik2021asymmetric}: $\gamma_+=1$, $\gamma_-=4$, and $m=0.05$.
The weights for the different losses were set to $\lambda_{O}=5$, $\lambda_{S}=1$, and $\lambda_{L}=2$.
These values were chosen to balance the relative magnitudes of each loss term during early training.
No further hyperparameter tuning was performed.
During pretraining, we applied a set of data augmentations designed to improve robustness while preserving the spatial correspondence required for dense pseudo-label supervision.
For instance, random horizontal flipping was applied, along with random, light affine transformations.
Finally, random intensity shifts and random crop were also employed.
Spatial transformations were applied consistently across the B-scan and its associated pseudo-labels (i.e., the segmentation masks).
The presence/absence of each lesion type in the B-scan was derived dynamically from the (possibly augmented) segmentation pseudo-labels, by checking whether any pixel was assigned to a given lesion class.

\paragraph{\mname: Volume feature encoder pretraining}
For the MLLM, we used \textit{Qwen3.5-0.8B-Base}~\cite{qwen35blog}, a model that natively supports image and text inputs, and shows strong performance across a wide range of vision and language tasks.
Two tokens were used to delimit the vision input to the MLLM: \texttt{<|vision\_start|>} and \texttt{<|vision\_end|>}.
Both tokens are part of the MLLM vocabulary, and are prepended and appended, respectively, to the sequence of vision features from the VFE.
As optimizer, we used AdamW~\cite{loshchilov2018decoupled} with base learning rate $2\times10^{-4}$, $\beta_1=0.9$, $\beta_2=0.999$, and weight decay $0.01$.
A learning rate scheduler with cosine decay was used with minimum learning rate $0$.
The training lasted 10 epochs with batch size 1, to easily allow for the variable number of B-scans per volume, but gradient accumulation was used to simulate a batch size of 32.
The number of heads in the cross-attention layers of the Patch and Lesion Aggregators was set to 8 and 4, respectively.
MLP expansion ratio was always set to 4.
Mixed precision training was used throughout.
For data augmentation during VFE pretraining, we applied a light augmentation scheme designed to improve robustness with minimal distortion of clinically relevant features, including lesions and layer structure.
First, in some cases, a random subset of B-scans (uniformly sampled to preserve coverage of the volume, with a minimum of 7) was retained, simulating volumes with fewer acquired slices.
Independently, each of the following transformations was randomly applied: additive speckle noise, small rotations, a random resized crop, brightness scaling, and gamma correction.
These operations simulate the variability across acquisition devices and settings.
In order to preserve realistic inter-slice consistency, we applied all of them at the volume level.
For training, the maximum number of B-scans per volume was set to 256.

\paragraph{SOTA FMs and baselines.}
For each SOTA model, we utilized the original implementation and pretrained weights provided by the authors, keeping the same architecture, configuration, and data normalization.
These configurations are as follows.
OCTCube~\cite{liu2026octcube} is based on ViT-L/16~\cite{dosovitskiy2021image} with image size $3\times256\times256$ for B-scans and $60\times256\times256$ for volumes, with images normalized to the range $[0, 1]$.
RETFound~\cite{zhou2023retfound} utilizes the same ViT-L/16 architecture, but with image size $224\times224$ for B-scans, which are normalized using ImageNet statistics.
VisionFM~\cite{qiu2024visionfm}, on the other hand, is based on a ViT-B/16~\cite{dosovitskiy2021image} with image size $224\times224$ for B-scans, and a custom normalization based on the mean and standard deviation of their pretraining dataset.
UrFound~\cite{yu2024urfound} is based on the same ViT-B/16 architecture and image size $224\times224$, but uses ImageNet normalization.
Finally, MIRAGE~\cite{morano2025mirage} is based on ViT-L/32~\cite{dosovitskiy2021image} with image size $512\times512$ for B-scans, and normalization to range $[0, 1]$.
We selected the ViT-L/32 over the ViT-B/32 model for MIRAGE, as it was reported to achieve better results in the original paper.
For the ablations, iBOT was used with the same configuration as in the original paper~\cite{zhou2021ibot}, except for minimal changes to adapt it to the OCT domain: B-scans were replicated to three channels, intensities were scaled to $[0,1]$, and the augmentations that are not meaningful for grayscale OCT (saturation and hue jitter, random grayscale conversion and solarization) were dropped.
The model was trained on the same pretraining dataset as \mnames for 15 epochs.
For the MAE baseline, we used the unimodal configuration from MIRAGE~\cite{morano2025mirage}.
In both cases, a ViT-B backbone was used with MIRAGE initialization.
For the models that provide a global representation token (e.g., \texttt{[CLS]}), we concatenated this token with the global average pooling of the patch features to form the final representation of the input, following Fecso et al.~\cite{fecso2025retfiner}.
In preliminary analyses, this approach was found to yield better results than using either the global token or the pooled features alone, especially for OCTCube.

\paragraph{Diagnosis and change detection.}
For all tasks using linear probing, we used AdamW~\cite{loshchilov2018decoupled} as optimizer, with base learning rate $10^{-3}$, $\beta_1=0.9$, $\beta_2=0.999$, and weight decay $0.01$, with a warmup of 10 epochs and then cosine decay to a minimum of $10^{-8}$.
Early stopping was used based on the validation set performance (MCC), with a patience of 20 epochs starting from epoch 20 and a minimum delta of $10^{-3}$.
If the validation MCC is within delta of the best, a validation loss lower by more than $10^{-3}$ counts as the new best checkpoint.
The final head was selected based on the performance on the validation set.
The batch size ($B$) was determined automatically as the largest power of two not exceeding both 64 and (rounded) one quarter of the number of training samples in the dataset: $B = \text{clip}\left(2^{\lfloor \log_2(\operatorname{round}(0.25 \cdot n)) \rfloor}, 1, \min(64, n)\right)$, where $n$ is the number of training samples in the dataset.
This ensures an adequate number of gradient updates per epoch.
The only data augmentation applied was random horizontal flipping.

\paragraph{Segmentation.}
For segmentation, we also used the AdamW optimizer with base learning rate $10^{-4}$, $\beta_1=0.9$, $\beta_2=0.999$, and weight decay $0.05$.
Batch size was set to 8, and early stopping was used based on the validation set performance (in terms of Dice score) with a patience of 50 epochs.
The final decoder was chosen according to the highest Dice score on the validation set.
The evaluation was performed on the full volume, following standard practice in the literature~\cite{fazekas2026sdretinanet,fazekas2025sdlayernet,he2021structured}.
Moreover, no scan from the test set was excluded from evaluation, even if it did not contain any segmented objects.
However, during training, only the scans which had at least one segmented object were utilized, mitigating the impact of class imbalance and increasing training stability and efficiency.
For augmentation, we used random horizontal flipping, random cropping, and intensity jittering (brightness, contrast) of 20\%.

\paragraph{Code.}
All the components of \mnames were implemented using Python 3.12 and PyTorch 2.11~\cite{paszke2019pytorch}, with CUDA 12.6, and trained on NVIDIA A100 GPUs.
In addition, some SOTA models use the \texttt{timm} library~\cite{wightman2019timm} (0.4.12) or \texttt{vit-pytorch} (1.24.1) for the implementation of the ViT backbones.
For evaluation and statistical analysis, we used \texttt{scikit-learn}~\cite{pedregosa2011scikitlearn} (1.8.0), \texttt{scipy}~\cite{virtanen2020scipy} (1.17.1), and \texttt{statsmodels}~\cite{seabold2010statsmodels} (0.14.6) libraries.
The full library versions and dependencies are listed in the \texttt{requirements.txt} file of the code repository.

\section{Data availability}

The data used for the pretraining and preliminary validation of our model are from in-house datasets: VIBES~\cite{gerendas2022validation} and 9C~\cite{oghbaie2024vlfatrollout}, respectively.
Due to privacy concerns, none of these datasets can be made publicly available.
On the other hand, all the data used for evaluation come from publicly available datasets.
With the exception of GOALS, all these datasets can be downloaded from the original sources, as listed in the following.
AMD-DME-3D~\cite{huang2026amddme3d} (\url{https://figshare.com/articles/dataset/Comprehensive_3D_Optical_Coherence_Tomography_Dataset_for_AMD_and_DME_Facilitating_Deep-Learning-Based_3D_Segmentation/30582035?file=59443823});
AMD-SD~\cite{hu2024amdsd} (\url{https://springernature.figshare.com/collections/AMD-SD_An_Optical_Coherence_Tomography_Image_Dataset_for_wet_AMD_Lesions_Segmentation/7157554});
AROI~\cite{melinscak2021aroi} (\url{https://ipg.fer.hr/ipg/resources/oct_image_database});
BanglaOCT2025~\cite{banglaoct2025} (\url{https://drive.google.com/drive/folders/1LOMXwcAAyyYc9ZzGt1LbUBdH-dGZJrTr});
Duke DME~\cite{chiu2015dukedme} (\url{https://people.duke.edu/~sf59/Chiu_BOE_2014_dataset.htm});
Duke iAMD~\cite{farsiu2014dukeiamd} (\url{https://people.duke.edu/~sf59/RPEDC_Ophth_2013_dataset.htm});
Duke Srinivasan~\cite{srinivasan2014fully} (\url{https://people.duke.edu/~sf59/Srinivasan_BOE_2014_dataset.htm});
GAMMA~\cite{wu2023gamma} (\url{https://gamma.grand-challenge.org/});
Harvard Glaucoma~\cite{luo2023harvard} (\url{https://github.com/Harvard-Ophthalmology-AI-Lab/Harvard-GDP});
Kermany~\cite{kermany2018dataset,kermany2018identifying} (\url{https://www.kaggle.com/datasets/paultimothymooney/kermany2018});
M3Ret~\cite{liu2025m3ret} (\url{https://drive.google.com/drive/folders/1mskJMpOQC-a2PAPXIHsAc1j4uOFUUWpV?usp=drive_link});
MARIO~\cite{zeghlache2025mario} (\url{https://zenodo.org/records/15270469});
MMC AMD~\cite{wang2022mmcamd} (\url{https://github.com/li-xirong/mmc-amd});
NEH~\cite{rasti2017nooreyehospital} (\url{https://hrabbani.site123.me/available-datasets/dataset-for-oct-classification-50-normal-48-amd-50-dme});
OAEFD~\cite{hughescano2022oaefd} (\url{https://github.com/Traslational-Visual-Health-Laboratory/OCT-AND-EYE-FUNDUS-DATASET});
OCT-C8~\cite{naren2021c8} (\url{https://www.kaggle.com/datasets/obulisainaren/retinal-oct-c8});
OCT-MD-MS~\cite{he2019octmdms} (\url{https://iacl.ece.jhu.edu/~aaron/data/OCT_Manual_Delineations-2018_June_29_b.zip});
OCTA-500~\cite{li2024octa500} (\url{https://ieee-dataport.org/open-access/octa-500});
OCTAVE~\cite{kermany2025octave} (\url{https://zenodo.org/records/14580071});
OCTDL~\cite{kulyabin2024octdl} (\url{https://data.mendeley.com/datasets/sncdhf53xc/4});
OCTID~\cite{gholami2020octid} (\url{https://borealisdata.ca/dataverse/OCTID});
OIMHS~\cite{ye2023oimhs} (\url{https://springernature.figshare.com/articles/dataset/OIMHS_dataset/23508453?file=42522673});
OLIVES~\cite{prabhushankar2022olives} (\url{https://zenodo.org/records/7105232});
POAGD~\cite{maetschke2019poagd} (\url{https://zenodo.org/records/1481223});
RETOUCH~\cite{bogunovic2019retouch} (\url{https://retouch.grand-challenge.org/});
RVO-ME~\cite{xiong2026rvome} (\url{https://figshare.com/articles/dataset/RVO-Lesion_A_Dual-Task_OCT_Dataset_for_Joint_Segmentation_and_Detection_of_Macular_Lesions_in_Retinal_Vein_Occlusion/29804435/1?file=56848025});
UMN~\cite{rashno2018umn} (\url{https://people.ece.umn.edu/users/parhi/.DATA/}).
GOALS~\cite{fang2022goals}, instead, was downloaded from the MIRAGE GitHub repository (\url{https://github.com/j-morano/MIRAGE}).
To facilitate reproducibility, we provide the splits and preprocessing code used in this study in our GitHub repository: \url{https://github.com/j-morano/\mname}.

\section{Code availability}

The code for this study as well as the weights of our pretrained model are available on GitHub: \url{https://github.com/j-morano/\mname}.

\section{Acknowledgments}

This work was supported in part by the Austrian Federal Ministry of Economy, Energy and Tourism, the National Foundation for Research, Technology and Development, the Christian Doppler Research Association, Heidelberg Engineering, and the Austrian Science Fund (FWF) (grant 10.55776/FG9).

\section{Author contributions}

J.M. conceived the methodology, designed and executed the experiments, conducted the subsequent statistical analyses, and prepared the manuscript.
B.F. helped with the data preparation, developed and executed the pseudo-labeling method, and contributed to the manuscript.
T.E. helped with the design of the method.
G.F. contributed to the data preparation.
P.W. helped with the design of the method and some evaluations.
S.S. contributed to the collection and preparation of the pretraining dataset.
H.B. contributed to the design of the experiments, the analysis of the results, and the manuscript.

\section{Competing interests}

The authors declare no competing interests.

%% file: supplementary.tex
\appendix

\begin{center}
\textbf{\huge Supplementary Information}\\[0.4cm]
{\Large \mname: A clinically guided foundation model for multi-level analysis of retinal optical coherence tomography}
\vspace{0.5cm}
\end{center}

\begin{center}
{\footnotesize\color{black!65}\textit{Note: Citation numbers in this document follow the reference list of the main manuscript.}}
\end{center}

\vspace{0.5cm}

\setcounter{page}{1}

\setcounter{figure}{0}
\setcounter{table}{0}

\renewcommand{\figurename}{Supplementary Fig.}

\renewcommand{\tablename}{Supplementary Table}

\renewcommand{\thesection}{\arabic{section}}

\makeatletter
\renewcommand{\section}{\@startsection{section}{1}{0pt}%
  {-2ex \@plus -1ex \@minus -.2ex}%
  {1em \@plus .2em}%
  {\normalfont\Large\bfseries}}
\makeatother

\definecolor{colRETFound}{rgb}{0.420,0.076,0.078}
\definecolor{colVisionFM}{rgb}{0.500,0.249,0.027}
\definecolor{colUrFound}{rgb}{0.045,0.373,0.406}
\definecolor{colOCTCube}{rgb}{0.086,0.314,0.086}
\definecolor{colMIRAGE}{rgb}{0.061,0.233,0.353}
\definecolor{colOURS}{rgb}{0.42,0.30,0.55}
\definecolor{colOURSBscans}{rgb}{0.45,0.35,0.60}

\section{Supplementary Note 1: Extended results}%
\label{sec:s:extended_results}

In the following, we provide the results per dataset for \mnames and state-of-the-art models across OCT volume diagnosis (Supplementary Table~\ref{tab:s:3d_per_dataset}), retrieval (Supplementary Table~\ref{tab:s:retrieval_per_dataset}), B-scan diagnosis (Supplementary Table~\ref{tab:s:2d_per_dataset}), change detection (Supplementary Table~\ref{tab:s:chd}), and segmentation (Supplementary Table~\ref{tab:s:seg_per_dataset}).
The average results across datasets for each task type are also provided in each case.

To facilitate the readability of the results, we provide an overview of the performance of \mnames and competing methods for all types of tasks and datasets in Supplementary Fig.~\ref{fig:s:results_overview}.
This figure shows performance as heatmaps.
In addition, we color-coded and highlighted in bold the best results per dataset and metric in the tables.
As in the plots of the main text,
\textcolor{colOURS}{\textbf{\mname}} is shown in purple;
\textcolor{colMIRAGE}{\textbf{MIRAGE}}~\cite{morano2025mirage}, in blue;
\textcolor{colOCTCube}{\textbf{OCTCube}}~\cite{liu2026octcube}, in green;
\textcolor{colUrFound}{\textbf{UrFound}}~\cite{yu2024urfound}, in teal;
\textcolor{colVisionFM}{\textbf{VisionFM}}~\cite{qiu2024visionfm}, in orange;
and \textcolor{colRETFound}{\textbf{RETFound}}~\cite{zhou2023retfound}, in red.
Statistical significance is denoted with asterisks, where $^{*}p<0.05$, $^{**}p<0.01$, and $^{***}p<0.001$.
The specific statistical tests used for each experiment are described in the respective captions of the tables.
Standard deviations are provided in parentheses for each result.

The full list of datasets with their corresponding information (diseases, number of samples, types of tasks, etc.) is provided in Supplementary Note~\ref{sec:s:datasets}.

\begin{figure}[h]
    \centering
    \includegraphics[width=\linewidth]{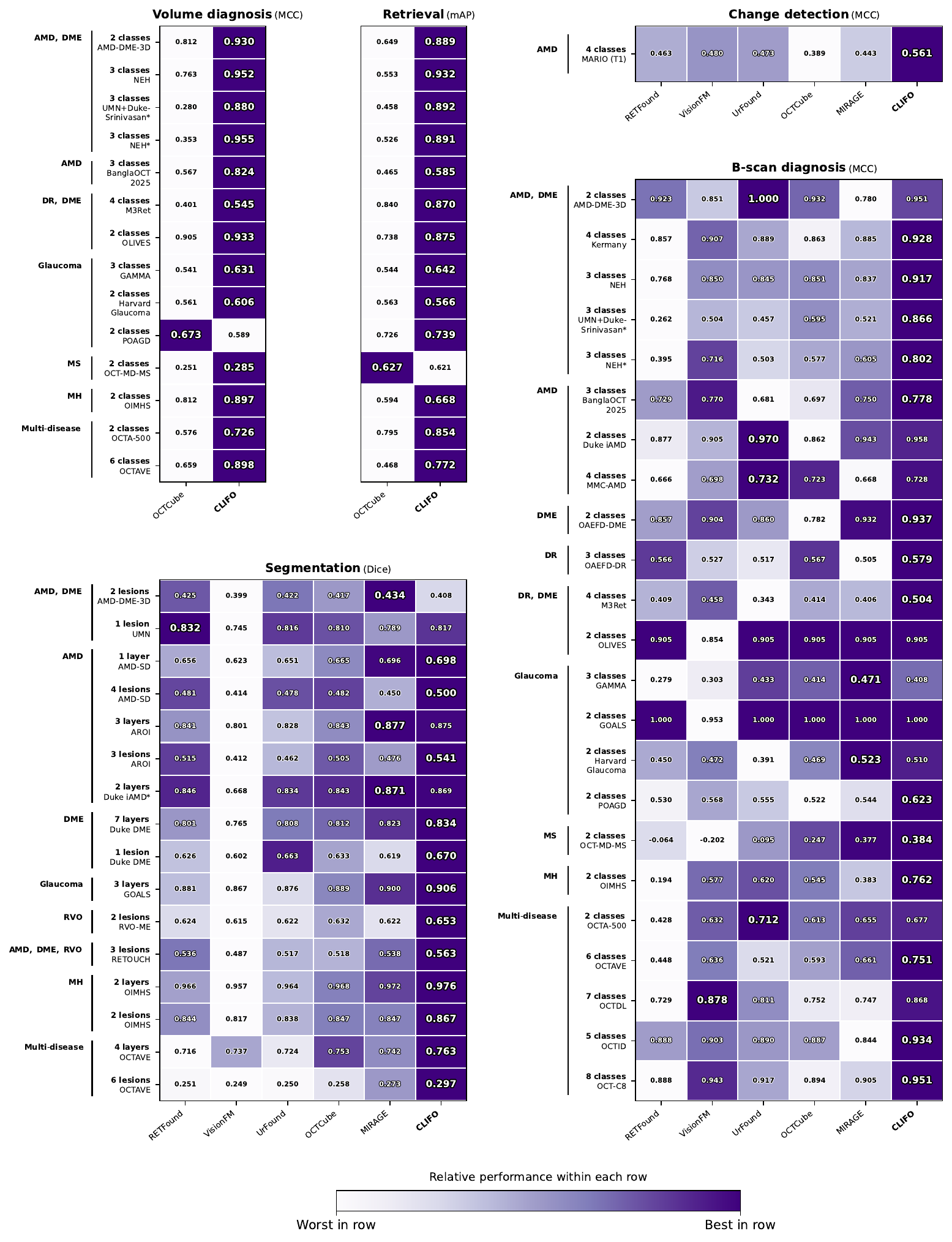}
    \caption{%
        \textbf{Performance overview across all task types and datasets.}
        Heatmaps are organized by task type.
        Each row corresponds to a dataset, and each column corresponds to a model.
        Datasets are grouped by disease.
        Disease groups were defined based on the diseases represented in the datasets, i.e., for each dataset, the disease group corresponds to the specific disease or combination of diseases covered by its diagnostic labels.
        The color of each cell corresponds to the relative performance of the model for that dataset, with darker colors indicating better performance.
        The results for each dataset represent the average over seeds.
        *Cross-dataset evaluations (model tested on that dataset but trained on another).
    }%
    \label{fig:s:results_overview}
\end{figure}

\clearpage

\footnotesize

{\setlength{\tabcolsep}{4pt}
\footnotesize
\begin{longtable}{llllll}
\caption{\textbf{OCT volume diagnosis results.} Per-dataset performance comparison across models. Best results are shown in \textbf{bold}. Stars mark \mnames (60) vs OCTCube (60) and \mnames (all) vs OCTCube (60). Significance test: one-sided paired sign-flip randomization test across training runs within each dataset, and across datasets for the average. $^{*}p<0.05$, $^{**}p<0.01$, $^{***}p<0.001$.} \label{tab:s:3d_per_dataset} \\
\toprule
\textbf{Dataset} & \textbf{Model} & \textbf{MCC} & \textbf{BAcc} & \textbf{AUROC} & \textbf{AP} \\
\midrule
\endfirsthead
\multicolumn{6}{c}{\tablename\ \thetable{} -- continued from previous page} \\
\toprule
\textbf{Dataset} & \textbf{Model} & \textbf{MCC} & \textbf{BAcc} & \textbf{AUROC} & \textbf{AP} \\
\midrule
\endhead
\midrule
\multicolumn{6}{r}{\textit{continued on next page}} \\
\endfoot
\bottomrule
\endlastfoot
\rowcolor{gray!10}\cellcolor{white}%
AMD-DME-3D & \textcolor{colOCTCube}{OCTCube (60)} & 0.812 {\scriptsize\mdseries(0.000)} & 0.912 {\scriptsize\mdseries(0.000)} & \textcolor{colOCTCube}{\textbf{1.000 {\scriptsize\mdseries(0.000)}}} & \textcolor{colOCTCube}{\textbf{1.000 {\scriptsize\mdseries(0.000)}}} \\
 & \textcolor{colOURSBscans}{\mnames (60)} & \textcolor{colOURSBscans}{\textbf{0.970$^{*}$ {\scriptsize\mdseries(0.079)}}} & \textcolor{colOURSBscans}{\textbf{0.986$^{*}$ {\scriptsize\mdseries(0.038)}}} & 0.998 {\scriptsize\mdseries(0.006)} & 0.998 {\scriptsize\mdseries(0.005)} \\
\rowcolor{gray!10}\cellcolor{white}%
 & \textcolor{colOURS}{\mnames (all)} & 0.930$^{*}$ {\scriptsize\mdseries(0.070)} & 0.962$^{*}$ {\scriptsize\mdseries(0.034)} & 0.994 {\scriptsize\mdseries(0.015)} & 0.995 {\scriptsize\mdseries(0.013)} \\
\midrule
\rowcolor{gray!10}\cellcolor{white}%
BanglaOCT2025 & \textcolor{colOCTCube}{OCTCube (60)} & 0.567 {\scriptsize\mdseries(0.030)} & 0.715 {\scriptsize\mdseries(0.013)} & 0.889 {\scriptsize\mdseries(0.010)} & 0.825 {\scriptsize\mdseries(0.020)} \\
 & \textcolor{colOURSBscans}{\mnames (60)} & 0.781$^{**}$ {\scriptsize\mdseries(0.043)} & 0.845$^{**}$ {\scriptsize\mdseries(0.030)} & 0.955$^{**}$ {\scriptsize\mdseries(0.008)} & 0.929$^{**}$ {\scriptsize\mdseries(0.012)} \\
\rowcolor{gray!10}\cellcolor{white}%
 & \textcolor{colOURS}{\mnames (all)} & \textcolor{colOURS}{\textbf{0.824$^{**}$ {\scriptsize\mdseries(0.031)}}} & \textcolor{colOURS}{\textbf{0.875$^{**}$ {\scriptsize\mdseries(0.025)}}} & \textcolor{colOURS}{\textbf{0.966$^{**}$ {\scriptsize\mdseries(0.010)}}} & \textcolor{colOURS}{\textbf{0.945$^{**}$ {\scriptsize\mdseries(0.014)}}} \\
\midrule
\rowcolor{gray!10}\cellcolor{white}%
GAMMA & \textcolor{colOCTCube}{OCTCube (60)} & 0.541 {\scriptsize\mdseries(0.069)} & 0.619 {\scriptsize\mdseries(0.051)} & 0.875 {\scriptsize\mdseries(0.011)} & 0.780 {\scriptsize\mdseries(0.027)} \\
\end{longtable}
}

\begin{longtable}{lllll}
\caption{\textbf{Retrieval results.}
    Per-dataset performance.
    Best results per dataset and metric are shown in \textbf{bold}, except when there is a tie.
    Statistical significance between the best and second best models across datasets was assessed using a one-sided paired sign-flip test:
    $^{*}p<0.05$, $^{**}p<0.01$, $^{***}p<0.001$.
} \label{tab:s:retrieval_per_dataset} \\
\toprule
\textbf{Dataset} & \textbf{Model} & \textbf{mAP} & \textbf{Top-1} & \textbf{Top-5} \\
\midrule
\endfirsthead

    \multicolumn{5}{c}{\tablename\ \thetable{: Retrieval results} -- \textit{(continued)}} \\
\toprule
\textbf{Dataset} & \textbf{Model} & \textbf{mAP} & \textbf{Top-1} & \textbf{Top-5} \\
\midrule
\endhead

\midrule
\multicolumn{5}{r}{\textit{continues on next page}} \\
\endfoot

\bottomrule
\endlastfoot
\rowcolor{gray!10}\cellcolor{white}%
AMD-DME-3D & \textcolor{colOCTCube}{OCTCube} & 0.649 & 0.833 & 1.000 \\
 & \textcolor{colOURS}{\mname} & \textcolor{colOURS}{\textbf{0.889}} & \textcolor{colOURS}{\textbf{0.981}} & \textcolor{colOURS}{\textbf{1.000}} \\
\midrule
\rowcolor{gray!10}\cellcolor{white}%
BanglaOCT2025 & \textcolor{colOCTCube}{OCTCube} & 0.465 & 0.608 & 0.942 \\
 & \textcolor{colOURS}{\mname} & \textcolor{colOURS}{\textbf{0.585}} & \textcolor{colOURS}{\textbf{0.792}} & \textcolor{colOURS}{\textbf{0.958}} \\
\midrule
\rowcolor{gray!10}\cellcolor{white}%
GAMMA & \textcolor{colOCTCube}{OCTCube} & 0.544 & 0.550 & 0.900 \\
 & \textcolor{colOURS}{\mname} & \textcolor{colOURS}{\textbf{0.642}} & \textcolor{colOURS}{\textbf{0.575}} & \textcolor{colOURS}{\textbf{0.975}} \\
\midrule
\rowcolor{gray!10}\cellcolor{white}%
Harvard Glaucoma & \textcolor{colOCTCube}{OCTCube} & 0.563 & \textcolor{colOCTCube}{\textbf{0.658}} & 0.952 \\
 & \textcolor{colOURS}{\mname} & \textcolor{colOURS}{\textbf{0.566}} & 0.655 & \textcolor{colOURS}{\textbf{0.956}} \\
\end{longtable}

\clearpage

{\setlength{\tabcolsep}{4pt}
\footnotesize
\begin{longtable}{llllll}
\caption{\textbf{B-scan diagnosis results.} Per-dataset performance comparison across models. Best results are shown in \textbf{bold}, and second best, \underline{underlined}. Stars mark the best model against the second best. Significance: one-sided paired sign-flip randomization test across training runs within each dataset, and across datasets for the average. $^{*}p<0.05$, $^{**}p<0.01$, $^{***}p<0.001$.} \label{tab:s:2d_per_dataset} \\
\toprule
\textbf{Dataset} & \textbf{Model} & \textbf{MCC} & \textbf{BAcc} & \textbf{AUROC} & \textbf{AP} \\
\midrule
\endfirsthead
\multicolumn{6}{c}{\tablename\ \thetable{} -- continued from previous page} \\
\toprule
\textbf{Dataset} & \textbf{Model} & \textbf{MCC} & \textbf{BAcc} & \textbf{AUROC} & \textbf{AP} \\
\midrule
\endhead
\midrule
\multicolumn{6}{r}{\textit{continued on next page}} \\
\endfoot
\bottomrule
\endlastfoot
\rowcolor{gray!10}\cellcolor{white}%
AMD-DME-3D & \textcolor{colRETFound}{RETFound} & 0.923 {\scriptsize\mdseries(0.024)} & 0.966 {\scriptsize\mdseries(0.011)} & 0.992 {\scriptsize\mdseries(0.002)} & 0.992 {\scriptsize\mdseries(0.002)} \\
 & \textcolor{colVisionFM}{VisionFM} & 0.851 {\scriptsize\mdseries(0.060)} & 0.923 {\scriptsize\mdseries(0.027)} & 0.983 {\scriptsize\mdseries(0.010)} & 0.985 {\scriptsize\mdseries(0.009)} \\
\rowcolor{gray!10}\cellcolor{white}%
 & \textcolor{colUrFound}{UrFound} & \textcolor{colUrFound}{\textbf{1.000$^{*}$ {\scriptsize\mdseries(0.000)}}} & \textcolor{colUrFound}{\textbf{1.000$^{*}$ {\scriptsize\mdseries(0.000)}}} & \underline{1.000 {\scriptsize\mdseries(0.000)}} & \underline{1.000 {\scriptsize\mdseries(0.000)}} \\
 & \textcolor{colOCTCube}{OCTCube} & 0.932 {\scriptsize\mdseries(0.000)} & 0.971 {\scriptsize\mdseries(0.000)} & 0.997 {\scriptsize\mdseries(0.003)} & 0.997 {\scriptsize\mdseries(0.002)} \\
\rowcolor{gray!10}\cellcolor{white}%
 & \textcolor{colMIRAGE}{MIRAGE} & 0.780 {\scriptsize\mdseries(0.084)} & 0.896 {\scriptsize\mdseries(0.043)} & 0.976 {\scriptsize\mdseries(0.020)} & 0.979 {\scriptsize\mdseries(0.017)} \\
 & \textcolor{colOURS}{\mname} & \underline{0.951 {\scriptsize\mdseries(0.033)}} & \underline{0.977 {\scriptsize\mdseries(0.016)}} & \textcolor{colOURS}{\textbf{1.000 {\scriptsize\mdseries(0.000)}}} & \textcolor{colOURS}{\textbf{1.000 {\scriptsize\mdseries(0.000)}}} \\
\midrule
\rowcolor{gray!10}\cellcolor{white}%
BanglaOCT2025 & \textcolor{colRETFound}{RETFound} & 0.729 {\scriptsize\mdseries(0.028)} & 0.818 {\scriptsize\mdseries(0.015)} & \underline{0.933 {\scriptsize\mdseries(0.003)}} & \underline{0.879 {\scriptsize\mdseries(0.005)}} \\
 & \textcolor{colVisionFM}{VisionFM} & \underline{0.770 {\scriptsize\mdseries(0.038)}} & \textcolor{colVisionFM}{\textbf{0.846 {\scriptsize\mdseries(0.025)}}} & 0.928 {\scriptsize\mdseries(0.009)} & 0.874 {\scriptsize\mdseries(0.012)} \\
\end{longtable}
}

\begin{longtable}{lllll}
\caption{\textbf{Change detection results.}
    Performance comparison across models.
    Best results are shown in \textbf{bold}; second best, \underline{underlined}.
    Significance of best vs. second best was assessed using a one-sided paired sign-flip randomization test over seeds:
    $^{*}p<0.05$, $^{**}p<0.01$, $^{***}p<0.001$.
}
\label{tab:s:chd} \\
\toprule
\textbf{Model} & \textbf{MCC} & \textbf{BAcc} & \textbf{AUROC} & \textbf{AP} \\
\midrule
\endfirsthead
    \multicolumn{5}{c}{\tablename\ \thetable{} -- \textit{(continued)}} \\
\toprule
\textbf{Model} & \textbf{MCC} & \textbf{BAcc} & \textbf{AUROC} & \textbf{AP} \\
\midrule
\endhead
\midrule
\multicolumn{5}{r}{\textit{continues on next page}} \\
\endfoot
\bottomrule
\endlastfoot
\rowcolor{gray!10}%
\textcolor{colOCTCube}{OCTCube} & 0.389 {\scriptsize\mdseries(0.005)} & 0.625 {\scriptsize\mdseries(0.008)} & 0.794 {\scriptsize\mdseries(0.003)} & 0.784 {\scriptsize\mdseries(0.002)} \\
\textcolor{colMIRAGE}{MIRAGE} & 0.443 {\scriptsize\mdseries(0.009)} & 0.652 {\scriptsize\mdseries(0.008)} & 0.840 {\scriptsize\mdseries(0.005)} & 0.829 {\scriptsize\mdseries(0.003)} \\
\rowcolor{gray!10}%
\textcolor{colRETFound}{RETFound} & 0.463 {\scriptsize\mdseries(0.005)} & 0.655 {\scriptsize\mdseries(0.007)} & 0.849 {\scriptsize\mdseries(0.002)} & 0.824 {\scriptsize\mdseries(0.002)} \\
\textcolor{colUrFound}{UrFound} & 0.473 {\scriptsize\mdseries(0.005)} & \underline{0.659 {\scriptsize\mdseries(0.009)}} & \underline{0.852 {\scriptsize\mdseries(0.004)}} & 0.832 {\scriptsize\mdseries(0.002)} \\
\rowcolor{gray!10}%
\textcolor{colVisionFM}{VisionFM} & \underline{0.480 {\scriptsize\mdseries(0.026)}} & 0.633 {\scriptsize\mdseries(0.017)} & 0.851 {\scriptsize\mdseries(0.016)} & \underline{0.833 {\scriptsize\mdseries(0.010)}} \\
\textcolor{colOURS}{\mname} & \textcolor{colOURS}{\textbf{0.561$^{***}$ {\scriptsize\mdseries(0.015)}}} & \textcolor{colOURS}{\textbf{0.720$^{***}$ {\scriptsize\mdseries(0.011)}}} & \textcolor{colOURS}{\textbf{0.889$^{***}$ {\scriptsize\mdseries(0.007)}}} & \textcolor{colOURS}{\textbf{0.876$^{***}$ {\scriptsize\mdseries(0.003)}}} \\
\end{longtable}

\begin{longtable}{llll}
    \caption{\textbf{Segmentation results.}
    Per-dataset segmentation performance comparison across models. Mean (SD) across volumes within each dataset (seeds averaged per volume), and across dataset-tasks for the average. Best results are shown in \textbf{bold}, and second best, \underline{underlined}. Stars mark the best model against the second best. Significance: one-sided paired sign-flip randomization test over volumes within each dataset, and over dataset-tasks for the average. $^{*}p<0.05$, $^{**}p<0.01$, $^{***}p<0.001$.} \label{tab:s:seg_per_dataset} \\
\toprule
\textbf{Dataset} & \textbf{Model} & \textbf{Dice} & \textbf{HD95} \\
\midrule
\endfirsthead
\multicolumn{4}{c}{\tablename\ \thetable{} -- continued from previous page} \\
\toprule
\textbf{Dataset} & \textbf{Model} & \textbf{Dice} & \textbf{HD95} \\
\midrule
\endhead
\midrule
\multicolumn{4}{r}{\textit{continued on next page}} \\
\endfoot
\bottomrule
\endlastfoot
\rowcolor{gray!10}\cellcolor{white}%
AMD-DME-3D -- Lesions & \textcolor{colVisionFM}{VisionFM} & 0.399 {\scriptsize\mdseries(0.108)} & 27.099 {\scriptsize\mdseries(14.351)} \\
 & \textcolor{colUrFound}{UrFound} & 0.422 {\scriptsize\mdseries(0.093)} & \underline{24.002 {\scriptsize\mdseries(10.634)}} \\
\rowcolor{gray!10}\cellcolor{white}%
 & \textcolor{colOCTCube}{OCTCube} & 0.417 {\scriptsize\mdseries(0.087)} & 25.896 {\scriptsize\mdseries(12.899)} \\
 & \textcolor{colRETFound}{RETFound} & \underline{0.425 {\scriptsize\mdseries(0.091)}} & 25.169 {\scriptsize\mdseries(11.207)} \\
\rowcolor{gray!10}\cellcolor{white}%
 & \textcolor{colMIRAGE}{MIRAGE} & \textcolor{colMIRAGE}{\textbf{0.434 {\scriptsize\mdseries(0.092)}}} & 27.551 {\scriptsize\mdseries(16.952)} \\
 & \textcolor{colOURS}{\mname} & 0.408 {\scriptsize\mdseries(0.088)} & \textcolor{colOURS}{\textbf{23.134$^{*}$ {\scriptsize\mdseries(10.488)}}} \\
\midrule
\rowcolor{gray!10}\cellcolor{white}%
AMD-SD -- Layers & \textcolor{colVisionFM}{VisionFM} & 0.623 {\scriptsize\mdseries(0.244)} & \underline{74.824 {\scriptsize\mdseries(85.230)}} \\
 & \textcolor{colUrFound}{UrFound} & 0.651 {\scriptsize\mdseries(0.249)} & 85.065 {\scriptsize\mdseries(93.082)} \\
\end{longtable}

\normalsize

\clearpage
\section{Supplementary Note 2: Ablation studies} %
\label{sec:s:ablations}

In this section, we present the results of several ablation studies performed to assess the impact of different components of \mname: the volume feature encoder, the pretraining strategy, and pseudo-label supervision.

\subsection{The volume feature encoder is paramount for strong volume representations} %
\label{sec:s:vfe}

To assess the benefits of our volume feature encoder (VFE), we compare the performance of \mnames for report generation against a model trained with no learnable lesion and patch feature aggregation, but instead using simple pooling operations: average and max pooling, concatenated, for the lesion features, and \emph{adaptive} average pooling for the patch features (matching the same number of tokens as the queries in \mname).
This is the strategy used by some SOTA OCT FMs~\cite{zhou2023retfound,morano2025mirage,liu2026octcube} based on MAE~\cite{he2022mae}.
We do this comparison for both report generation (on our held-out validation set) and volume-level diagnosis (on the 14 corresponding tasks).

For the first evaluation, we used the BLEU-4~\cite{papineni2002bleu} and ROUGE-L~\cite{lin2004rouge} text-generation metrics, which are common in the NLP literature.
In addition, inspired by graph-based clinical report evaluation methods such as RadGraph~\cite{jain2021radgraph}, we also implemented a rule-based extraction of clinical findings.
In particular, we extracted triplets of the form \texttt{(finding, relation, location)}, and evaluated them using F1 over extracted triplet overlap.
The results of this analyses are shown in Supplementary Table~\ref{tab:report_generation} in terms of Triplet-F1, BLEU-4~\cite{papineni2002bleu}, and ROUGE-L~\cite{lin2004rouge}.
For volume-level diagnosis, the results are shown in Supplementary Table~\ref{tab:3dabl}, where we report the average performance across 7 seeds in terms of MCC, AUROC, BAcc, and AP.

The results consistently show that the VFE, which incorporates learnable modules after the B-scan encoder, outperforms naive pooling.
Interestingly, the shallow MLP layer used to translate the aggregated features from our vision model to the MLLM input space already provides strong performance for both report generation and volume-level diagnosis, with consistent improvements over the naive pooling approach in this latter case.
However, the addition of the VFE, which allows for a more sophisticated, learnable aggregation of all the B-scan features, further improves the performance of \mnames in both tasks, with significant differences in terms of MCC and BAcc for volume-level diagnosis.
This shows that, while the representations learned by the B-scan encoder are already meaningful, the VFE leads to substantially stronger representations at the volume level.

\begin{table}[h]
\centering
    \caption{\textbf{Performance comparison of \mnames variants using different volume-level aggregation strategies, evaluated in terms of report generation quality.} Pool: average pooling of all B-scan and lesion features. MLP: multi-layer perceptron used for adapting the pooled features to the input dimension of the MLLM. VFE: volume feature encoder aggregating all B-scans and lesion features into a compact volume representation. Best results in \textbf{bold}.}
\label{tab:report_generation}
\begin{tabular}{lccc}
\toprule
\textbf{Aggregation} & \textbf{Triplet-F1 (micro)} & \textbf{BLEU-4} & \textbf{ROUGE-L} \\
\midrule
\rowcolor{gray!10}%
Pool + MLP & 0.631 & 0.034 & 0.517 \\
VFE + MLP & \textbf{0.643} & \textbf{0.040} & \textbf{0.527} \\
\bottomrule
\end{tabular}
\end{table}

\begin{table}[h]
\centering
\caption{\textbf{Performance comparison of \mnames variants using different volume-level aggregation strategies, evaluated on volume-level diagnosis.} Pool: average pooling of all B-scan and lesion features. MLP: multi-layer perceptron used for adapting the pooled features to the input dimension of the MLLM. VFE: volume feature encoder aggregating all B-scans and lesion features into a compact volume representation. Best results in \textbf{bold}, second best \underline{underlined}. Significance of best vs. second best (one-sided paired sign-flip randomization test across datasets): $^{*}p<0.05$, $^{**}p<0.01$.}
\label{tab:3dabl}
\begin{tabular}{lllll}
\toprule
\textbf{Model} & \textbf{MCC} & \textbf{BAcc} & \textbf{AUROC} & \textbf{AP} \\
\midrule
\rowcolor{gray!10}%
Pool & 0.712 {\scriptsize\mdseries(0.271)} & \underline{0.811 {\scriptsize\mdseries(0.161)}} & 0.921 {\scriptsize\mdseries(0.146)} & 0.915 {\scriptsize\mdseries(0.119)} \\
Pool + MLP & \underline{0.721 {\scriptsize\mdseries(0.242)}} & 0.810 {\scriptsize\mdseries(0.151)} & \underline{0.933 {\scriptsize\mdseries(0.109)}} & \underline{0.929 {\scriptsize\mdseries(0.092)}} \\
\rowcolor{gray!10}%
VFE + MLP & \textbf{0.761$^{*}$ {\scriptsize\mdseries(0.202)}} & \textbf{0.853$^{**}$ {\scriptsize\mdseries(0.115)}} & \textbf{0.935 {\scriptsize\mdseries(0.098)}} & \textbf{0.929 {\scriptsize\mdseries(0.084)}} \\
\bottomrule
\end{tabular}
\end{table}

\subsection{\mnames outperforms SSL methods used in other foundation models} %
\label{sec:s:pretraining}

To ensure that the improvements of \mnames over existing FMs are not due to our pretraining OCT data, but to our clinically guided approach, we
benchmarked \mnames against the most common SSL methods used
in the development of FMs for OCT:
iBOT~\cite{zhou2021ibot} (used in VisionFM) and MAE~\cite{he2022mae} (used in RETFound and OCTCube and, as a component, in UrFound and MIRAGE).
These methods were used to pretrain different models on the same OCT dataset as \mname.
The comparison was performed for both B-scan diagnosis and segmentation using linear heads.

Diagnosis results are shown in Supplementary Table~\ref{tab:cls_pret} in terms of MCC, AUROC, BAcc, and AP.
The statistical analysis between \mnames and each baseline was assessed using a one-sided paired sign-flip randomization test across datasets.
As shown in the table,
\mnames shows significant improvements over all baselines in all metrics.

Segmentation results are shown in Supplementary Table~\ref{tab:seg_pret}.
This comparison also shows stable improvements of \mnames over the pretraining baselines,
with significant differences with respect to both iBOT ($p<0.01$ and $p<0.05$ for Dice and HD95, respectively)
and MAE ($p<0.05$ for both metrics).
Interestingly, the ranking of the baseline models for segmentation is the opposite of that observed for diagnosis, suggesting that, in our setup, iBOT is more effective for global representation learning, while MAE is more effective for local representation learning.

These results demonstrate that the improvements of \mnames are mainly driven by the pretraining approach, which incorporates clinically meaningful information in the form of pseudo-labels, rather than by our OCT dataset.
This underscores the importance of adapting pretraining setups to the specific clinical needs of the target domain, rather than scaling up the amount of data with off-the-shelf SSL methods.

\begin{table}[h]
\centering
    \caption{\textbf{Performance comparison of \mname, iBOT and MAE (pretrained on the same dataset) for B-scan diagnosis.}
    Best results in \textbf{bold}.
    Significance of \mnames vs. each baseline
    (one-sided paired sign-flip randomization test across datasets): $^{**}p<0.01$, $^{***}p<0.001$.}
\label{tab:cls_pret}
\begin{tabular}{lllll}
\toprule
\textbf{Model} & \textbf{MCC} & \textbf{BAcc} & \textbf{AUROC} & \textbf{AP} \\
\midrule

\rowcolor{gray!10}%
iBOT & 0.725$^{***}$ {\scriptsize\mdseries(0.234)} & 0.819$^{**}$ {\scriptsize\mdseries(0.152)} & 0.929$^{**}$ {\scriptsize\mdseries(0.111)} & 0.911$^{**}$ {\scriptsize\mdseries(0.105)} \\
MAE & 0.715$^{**}$ {\scriptsize\mdseries(0.222)} & 0.806$^{***}$ {\scriptsize\mdseries(0.155)} & 0.933$^{**}$ {\scriptsize\mdseries(0.091)} & 0.909$^{**}$ {\scriptsize\mdseries(0.092)} \\
\rowcolor{gray!10}%
\mname & \textbf{0.771 {\scriptsize\mdseries(0.188)}} & \textbf{0.846 {\scriptsize\mdseries(0.134)}} & \textbf{0.944 {\scriptsize\mdseries(0.081)}} & \textbf{0.925 {\scriptsize\mdseries(0.089)}} \\

\bottomrule
\end{tabular}
\end{table}

\begin{table}[h]
\centering
\caption{\textbf{Performance comparison of \mname, iBOT and MAE (pretrained on the same dataset) for segmentation.}
    Best results in \textbf{bold}.
    Significance of \mnames vs. each baseline is computed using 
    a one-sided paired sign-flip randomization test across datasets: $^{*}p<0.05$, $^{**}p<0.01$.
}
\label{tab:seg_pret}
\begin{tabular}{lll}
\toprule
\textbf{Model} & \textbf{Dice} & \textbf{HD95} $\downarrow$ \\
\midrule

\rowcolor{gray!10}%
iBOT & 0.546$^{**}$ {\scriptsize\mdseries(0.195)} & 65.654$^{*}$ {\scriptsize\mdseries(62.535)} \\
MAE & 0.574$^{*}$ {\scriptsize\mdseries(0.217)} & 53.416$^{*}$ {\scriptsize\mdseries(42.807)} \\
\rowcolor{gray!10}%
\mname & \textbf{0.589 {\scriptsize\mdseries(0.209)}} & \textbf{49.515 {\scriptsize\mdseries(43.595)}} \\

\bottomrule
\end{tabular}
\end{table}

\clearpage

\subsection{Pseudo-label supervision significantly improves B-scan representations} %
\label{sec:s:abl_components}

To assess the contribution of the different components involving pseudo-label supervision, we trained three different versions of \mname, starting from a baseline using only SSL reconstruction (Rec) and adding one component at a time: pseudo-label segmentation (Rec+Seg) and lesion presence prediction (Rec+Seg+Les) through the \texttt{[LES]} token.
We followed the same evaluation protocol as in the previous section, with linear probing on the 23 B-scan-level diagnosis tasks and the 11 segmentation tasks.
However, for this comparison, the statistical analysis was done by comparing the performance of each version of the model against the previous one (i.e., the model without the last added component).

The results of this comparison are shown in Supplementary Tables~\ref{tab:cls_abl_components} and~\ref{tab:seg_abl_components}
for diagnosis
and segmentation, respectively.
As shown in the tables, the addition of the lesion presence supervision
produces the largest improvements in classification.
On the other hand, for segmentation, the largest differences are observed when adding pseudo-label segmentation.
This is consistent with the design of the components, which are intended to improve the quality of the global and local representations, respectively.

\begin{table}[h]
\centering
\caption{\textbf{Performance comparison of \mnames variants pretrained with different loss combinations on B-scan diagnosis tasks.}
    Rec: reconstruction (MAE) only; +Seg: adds pseudo-label segmentation; +Les: adds lesion-presence prediction.
    Best results in \textbf{bold}.
Significance of each model vs. previous model
(one-sided paired sign-flip randomization test across datasets): $^{*}p<0.05$, $^{**}p<0.01$.
}
\label{tab:cls_abl_components}
\resizebox{\textwidth}{!}{%
\begin{tabular}{lllll}
\toprule
\textbf{Model} & \textbf{MCC} & \textbf{BAcc} & \textbf{AUROC} & \textbf{AP} \\
\midrule

\rowcolor{gray!10}%
Rec & 0.715 {\scriptsize\mdseries(0.222)} & 0.806 {\scriptsize\mdseries(0.155)} & 0.933 {\scriptsize\mdseries(0.091)} & 0.909 {\scriptsize\mdseries(0.092)} \\
Rec+Seg & 0.728$^{*}$ {\scriptsize\mdseries(0.212)} & 0.813 {\scriptsize\mdseries(0.151)} & 0.929 {\scriptsize\mdseries(0.111)} & 0.908 {\scriptsize\mdseries(0.099)} \\
\rowcolor{gray!10}%
Rec+Seg+Les & \textbf{0.771$^{*}$ {\scriptsize\mdseries(0.188)}} & \textbf{0.846$^{*}$ {\scriptsize\mdseries(0.134)}} & \textbf{0.944$^{**}$ {\scriptsize\mdseries(0.081)}} & \textbf{0.925$^{**}$ {\scriptsize\mdseries(0.089)}} \\

\bottomrule
\end{tabular}
}
\end{table}

\begin{table}[h]
\centering
\caption{%
    \textbf{Performance comparison of \mnames variants pretrained with different loss combinations on segmentation tasks.}
    Rec: reconstruction (MAE) loss only; +Seg: adds the pseudo-label segmentation loss; +Les: adds the lesion-presence loss.
    Best results in \textbf{bold}.
    Significance of each model vs. previous is computed using one-sided paired sign-flip randomization test across datasets: $^{**}p<0.01$, $^{***}p<0.001$.
}
\label{tab:seg_abl_components}
\begin{tabular}{lll}
\toprule
\textbf{Model} & \textbf{Dice} & \textbf{HD95} $\downarrow$ \\
\midrule

\rowcolor{gray!10}%
Rec & 0.574 {\scriptsize\mdseries(0.217)} & 53.416 {\scriptsize\mdseries(42.807)} \\
Rec+Seg & \textbf{0.591$^{***}$ {\scriptsize\mdseries(0.211)}} & 50.028$^{**}$ {\scriptsize\mdseries(42.324)} \\
\rowcolor{gray!10}%
Rec+Seg+Les & 0.589 {\scriptsize\mdseries(0.209)} & \textbf{49.515 {\scriptsize\mdseries(43.595)}} \\

\bottomrule
\end{tabular}
\end{table}

\clearpage

\section{Supplementary Note 3: Efficiency analysis} %
\label{sec:s:efficiency}

In this section, we analyze the efficiency of the proposed method against OCTCube in terms of labeled data and computational cost.
The labeled data efficiency is evaluated in the volume classification tasks by limiting the numbers of samples per class for training, while computational cost is measured using simulated input volumes with different numbers of B-scans.

\paragraph{Labeled data efficiency.} %
For this evaluation, we followed a few-shot learning approach, where we trained a linear head on different maximum amounts of labeled data per class (1, 2, 5, 7, 10, 15, 20, 30, and all) for each 3D dataset (7 seeds), and then evaluated the performance of the model on the corresponding test set.
The results are shown in Supplementary Table~\ref{tab:data_efficiency}.
The performance for each $n$-shot setting was first averaged across all datasets for each seed, and then averaged across seeds.
The standard deviation reflects the variability across seeds.
These results show a clear advantage of \mnames over OCTCube, with the largest differences observed for the lowest number of labeled samples.
For example, for 1-shot, \mnames achieves an MCC of 0.493 vs. 0.229 for OCTCube, and an AUROC of 0.835 vs. 0.664.
Notably, \mnames only needs five labeled samples per class to clearly surpass the best performance of OCTCube: MCC of 0.672 vs. 0.578 and AUROC of 0.903 vs. 0.881.
For larger numbers of labeled samples, we observe the differences between \mnames and OCTCube in terms of AUROC becoming smaller.
However, in terms of MCC, we observe a relatively constant difference of $\sim$0.18 between the two models, even for the largest number of labeled samples.
These results highlight the suitability of \mnames for downstream applications with limited labeled data.

\begin{table}[h]
\centering
\caption{
    \textbf{Data efficiency comparison (few-shot).}
    Performance of \mnames and OCTCube on the 3D datasets for different numbers of maximum labeled samples per class.
    Mean MCC and AUROC across datasets and seeds, along with standard deviations, are reported.
}
\label{tab:data_efficiency}
\begin{tabular}{lllll}
\toprule
 & \multicolumn{2}{c}{\textbf{\mname}} & \multicolumn{2}{c}{\textbf{OCTCube}} \\
\cmidrule(lr){2-3} \cmidrule(lr){4-5}
\textbf{N per class} & \textbf{MCC} & \textbf{AUROC} & \textbf{MCC} & \textbf{AUROC} \\
\midrule
\rowcolor{gray!10}%
1 & 0.493 {\scriptsize\mdseries(0.064)} & 0.835 {\scriptsize\mdseries(0.024)} & 0.229 {\scriptsize\mdseries(0.053)} & 0.664 {\scriptsize\mdseries(0.032)} \\
2 & 0.571 {\scriptsize\mdseries(0.046)} & 0.882 {\scriptsize\mdseries(0.019)} & 0.321 {\scriptsize\mdseries(0.054)} & 0.734 {\scriptsize\mdseries(0.039)} \\
\rowcolor{gray!10}%
5 & 0.672 {\scriptsize\mdseries(0.024)} & 0.903 {\scriptsize\mdseries(0.014)} & 0.409 {\scriptsize\mdseries(0.032)} & 0.796 {\scriptsize\mdseries(0.018)} \\
7 & 0.681 {\scriptsize\mdseries(0.023)} & 0.912 {\scriptsize\mdseries(0.007)} & 0.450 {\scriptsize\mdseries(0.031)} & 0.817 {\scriptsize\mdseries(0.018)} \\
\rowcolor{gray!10}%
10 & 0.703 {\scriptsize\mdseries(0.015)} & 0.919 {\scriptsize\mdseries(0.007)} & 0.506 {\scriptsize\mdseries(0.040)} & 0.843 {\scriptsize\mdseries(0.019)} \\
15 & 0.705 {\scriptsize\mdseries(0.031)} & 0.917 {\scriptsize\mdseries(0.011)} & 0.535 {\scriptsize\mdseries(0.033)} & 0.860 {\scriptsize\mdseries(0.012)} \\
\rowcolor{gray!10}%
20 & 0.724 {\scriptsize\mdseries(0.017)} & 0.923 {\scriptsize\mdseries(0.006)} & 0.541 {\scriptsize\mdseries(0.021)} & 0.862 {\scriptsize\mdseries(0.012)} \\
30 & 0.738 {\scriptsize\mdseries(0.014)} & 0.925 {\scriptsize\mdseries(0.008)} & 0.559 {\scriptsize\mdseries(0.024)} & 0.872 {\scriptsize\mdseries(0.011)} \\
\rowcolor{gray!10}%
All & 0.749 {\scriptsize\mdseries(0.008)} & 0.932 {\scriptsize\mdseries(0.006)} & 0.578 {\scriptsize\mdseries(0.026)} & 0.881 {\scriptsize\mdseries(0.011)} \\
\bottomrule
\end{tabular}
\end{table}

\paragraph{Computational efficiency.}
Inference time and peak GPU memory were evaluated as a function of the number of B-scans per volume, selecting typical values from clinical practice: 7, 19, 25, 49, 97, 128, 256, and 512.
For this analysis, we used a workstation with an AMD Ryzen 7 5800X CPU and an NVIDIA GeForce RTX 3060 Ti GPU with 8GB of VRAM.
The results are shown in Supplementary Table~\ref{tab:efficiency}.
It can be observed that \mnames is substantially more efficient than OCTCube in terms of computation time, with a maximum speedup of 5.46$\times$ for 512 B-scans.
For \mname, computation time scales linearly with the number of B-scans, while for OCTCube, it scales polynomially (exponent $\sim$ 1.32).
These differences can be explained by the different architectures of the two models: \mnames (104M parameters) uses a 3D architecture based on ViT-Base that processes each B-scan independently and then integrates the features using the VFE (based on cross-attention and query self-attention), while OCTCube (307M parameters) uses a 3D architecture based on ViT-Large that processes all B-scans simultaneously, which is more computationally expensive due to the 3D scope of the attention mechanism.
There are also noticeable differences in memory usage when the number of B-scans is low, with the largest difference (3.02$\times$) being for 7 B-scans.
However, for larger numbers of B-scans, the memory usage of \mnames and OCTCube becomes similar.
These results can be explained by the larger architecture of OCTCube, which results in a higher fixed memory cost, even at low B-scan counts.
However, for larger numbers of B-scans, the use of FlashAttention~\cite{dao2022flashattention} (that makes the memory usage of the Attention mechanism scale linearly with the number of tokens) along with the 3D patch depth of 3 (which compresses every three B-scans into a single token)~\cite{liu2026octcube}, compensates for the larger architecture.
Notwithstanding, our model remains both faster and more memory efficient than OCTCube for all tested numbers of B-scans, underlining the efficiency of our design and its wider applicability to low-resource settings.

\begin{table}[h]
\centering
    \caption{\textbf{Computational efficiency comparison.}
    Inference time and peak GPU memory usage as a function of the number of B-scans per volume.
    Ratio columns show the relative time and memory usage of each model with respect to \mname.
}
\label{tab:efficiency}
\begin{tabular}{lllllcc}
\toprule
 & \multicolumn{2}{c}{\textbf{OCTCube}} & \multicolumn{2}{c}{\textbf{\mname}} & \multicolumn{2}{c}{\textbf{OCTCube} / \textbf{\mname}} \\
\cmidrule(lr){2-3} \cmidrule(lr){4-5} \cmidrule(lr){6-7}
\textbf{B-scans} & \textbf{Time} & \textbf{Mem.} & \textbf{Time} & \textbf{Mem.} & \textbf{Time} & \textbf{Mem.} \\
    & \textbf{(s)} & \textbf{(GB)} & \textbf{(s)} & \textbf{(GB)} & \textbf{ratio} & \textbf{ratio} \\
\midrule
\rowcolor{gray!10}%
7 & 0.023 & 1.91 & 0.022 & 0.63 & 1.04$\times$ & 3.02$\times$ \\
19 & 0.056 & 1.99 & 0.050 & 0.75 & 1.12$\times$ & 2.67$\times$ \\
\rowcolor{gray!10}%
25 & 0.075 & 2.01 & 0.063 & 0.80 & 1.18$\times$ & 2.52$\times$ \\
49 & 0.157 & 2.17 & 0.121 & 1.01 & 1.30$\times$ & 2.16$\times$ \\
\rowcolor{gray!10}%
97 & 0.402 & 2.51 & 0.233 & 1.44 & 1.73$\times$ & 1.74$\times$ \\
128 & 0.601 & 2.72 & 0.305 & 1.71 & 1.97$\times$ & 1.59$\times$ \\
\rowcolor{gray!10}%
256 & 1.903 & 3.61 & 0.609 & 2.85 & 3.12$\times$ & 1.27$\times$ \\
512 & 6.661 & 5.37 & 1.221 & 5.13 & 5.46$\times$ & 1.05$\times$ \\
\bottomrule
\end{tabular}
\end{table}

\clearpage
\section{Supplementary Note 4: Feature space analysis} %
\label{sec:s:feature_space_analysis}

We directly analyzed the feature space of OCTCube and \mnames using dimensionality reduction techniques.
In particular, for visualization, we used t-SNE~\cite{vandermaaten2008visualizing} to project the high-dimensional features of both models into a 2D space.
In Supplementary Fig.~\ref{fig:retrieval}, we show the t-SNE~\cite{vandermaaten2008visualizing} visualization of the features of both models for two multi-disease 3D datasets: our in-house 9C dataset~\cite{oghbaie2024vlfatrollout}, and the public OCTAVE dataset~\cite{kermany2025octave} (the t-SNE plots for the other 3D datasets are shown in Supplementary Fig.~\ref{fig:s:tsne}).
As shown in Supplementary Fig.~\ref{fig:retrieval}, the feature space of \mnames is well-organized, with volumes of the same class clustered together and relatively separated from the other classes.
In contrast, the feature space of OCTCube is less organized, with greater overlap between the classes.

\begin{figure}[h]
    \centering
    \includegraphics[width=\linewidth]{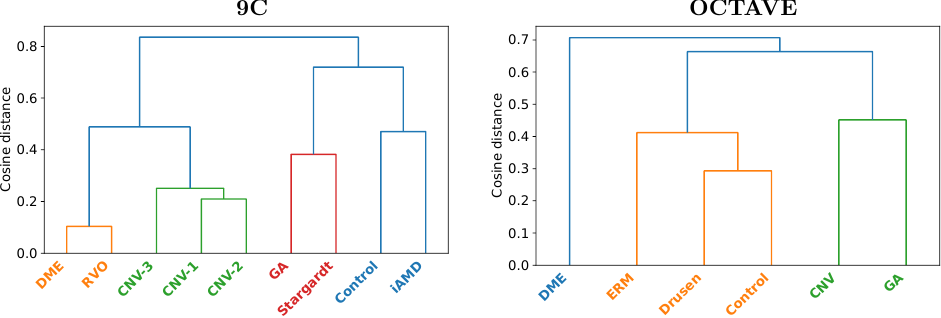}
    \caption{%
        \textbf{Class centroid dendrograms of \mnames for the 9C and OCTAVE datasets.}
        Class centroids were hierarchically clustered (average linkage, cosine distance).
        Classes merging below a percentage of the dendrogram's max height
        share a color (colors are assigned independently per panel).
        The number of colors gives a coarse, within-model estimate of separability.
    }%
    \label{fig:dendrograms}
\end{figure}

The feature space organization of \mnames was further analyzed by quantifying class centroid similarity.
For this analysis, class centroids were computed by averaging raw feature vectors per class, and pairwise cosine similarity between them was converted to a distance matrix (1 - similarity).
This matrix is then hierarchically clustered using average linkage, producing a dendrogram of how classes are organized in the model's feature space.
Supplementary Fig.~\ref{fig:dendrograms} shows the dendrograms of the class centroids of \mnames for the same two datasets.
As shown in the figure, \mnames recovered clinically coherent groupings: the three CNV subtypes formed a tight cluster, DME and RVO were grouped together, and GA clustered with Stargardt disease, while control and intermediate AMD (iAMD) formed a separate, related pair.
This structure broadly mirrors the clinical taxonomy of exudative/vascular disease (CNV, DME, RVO), atrophic disease (GA, Stargardt), and normal/mild disease (control, iAMD).
Moreover, it is consistent with the shared phenotype of RVO and DME of fluid accumulation~\cite{salmon2025kanski}.
Similar results were found for OCTAVE.
Here, \mnames grouped drusen and epiretinal membrane (ERM) closely with the control class, consistent with clinical evidence that both are common, often incidental findings on an otherwise healthy retina in older adults~\cite{salmon2025kanski}.
CNV and GA, two forms of late-stage AMD, were also grouped together and placed in a separate and more distant branch.
These findings suggest that the representation space of \mnames reflects clinically meaningful disease relationships.

\begin{figure}[h]
    \centering
    \includegraphics[width=\linewidth]{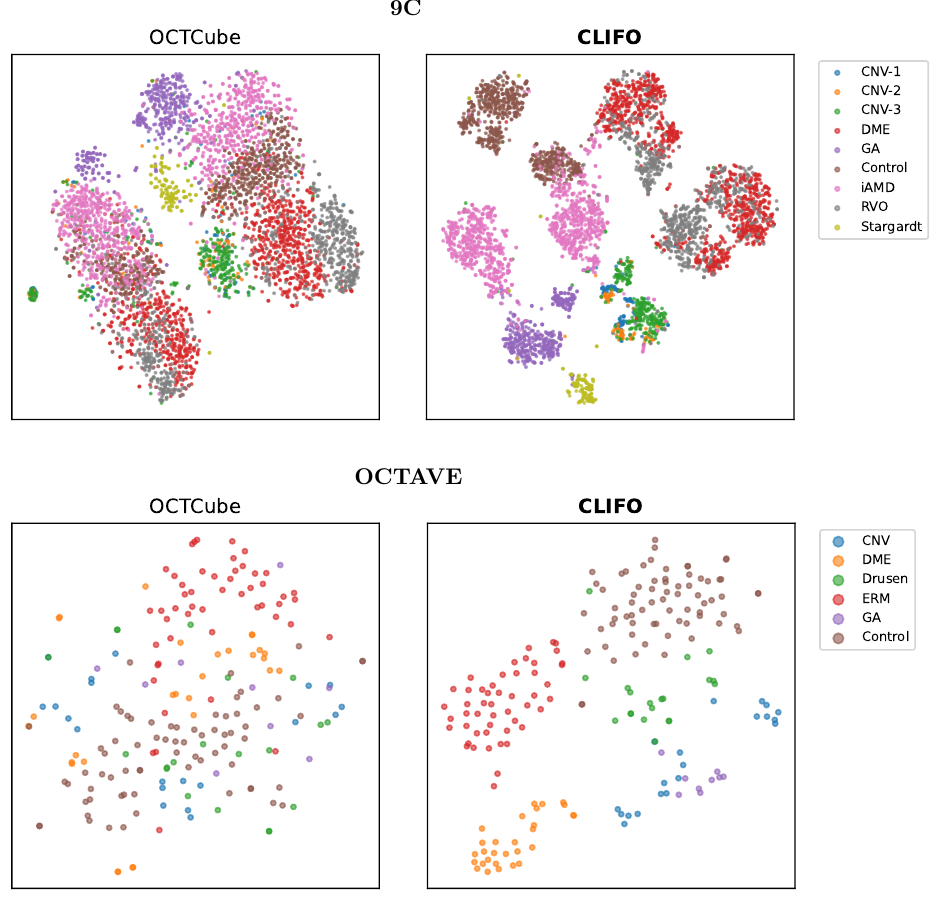}
    \caption{%
        \textbf{Feature space visualization of OCTCube and \mnames using t-SNE for the 9C and OCTAVE datasets.}
        Each point represents a volume, colored by its diagnostic label.
    }%
    \label{fig:retrieval}
\end{figure}

\begin{figure}[p]
    \centering
    \includegraphics[width=\linewidth]{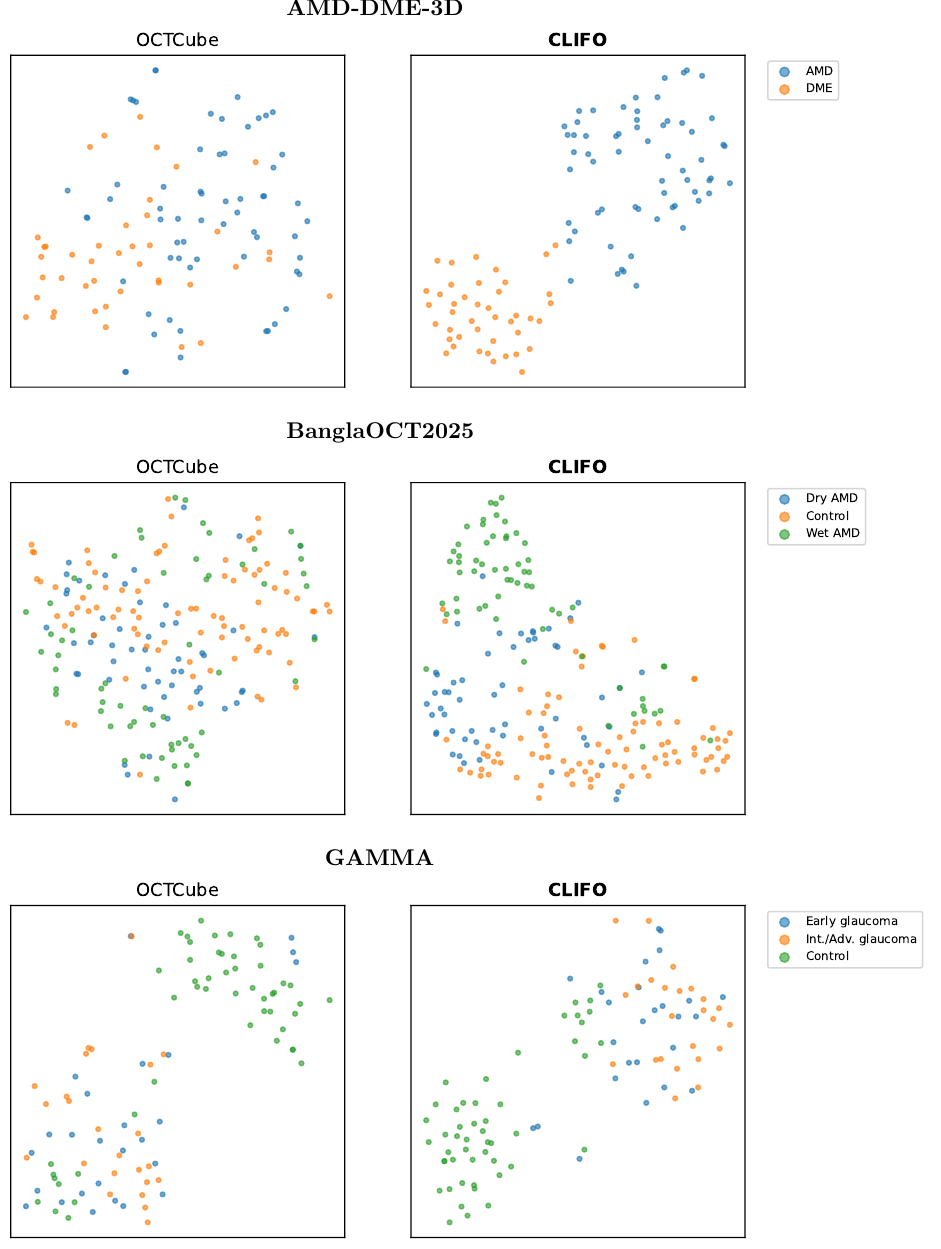}
    \caption{%
        \textbf{Feature space visualization of OCTCube and \mnames using t-SNE for 3D datasets.}
        Each point represents a volume, colored by its diagnostic label.
    }
    \label{fig:s:tsne}
\end{figure}
\begin{figure}[p]
    \ContinuedFloat
    \centering
    \includegraphics[width=\linewidth]{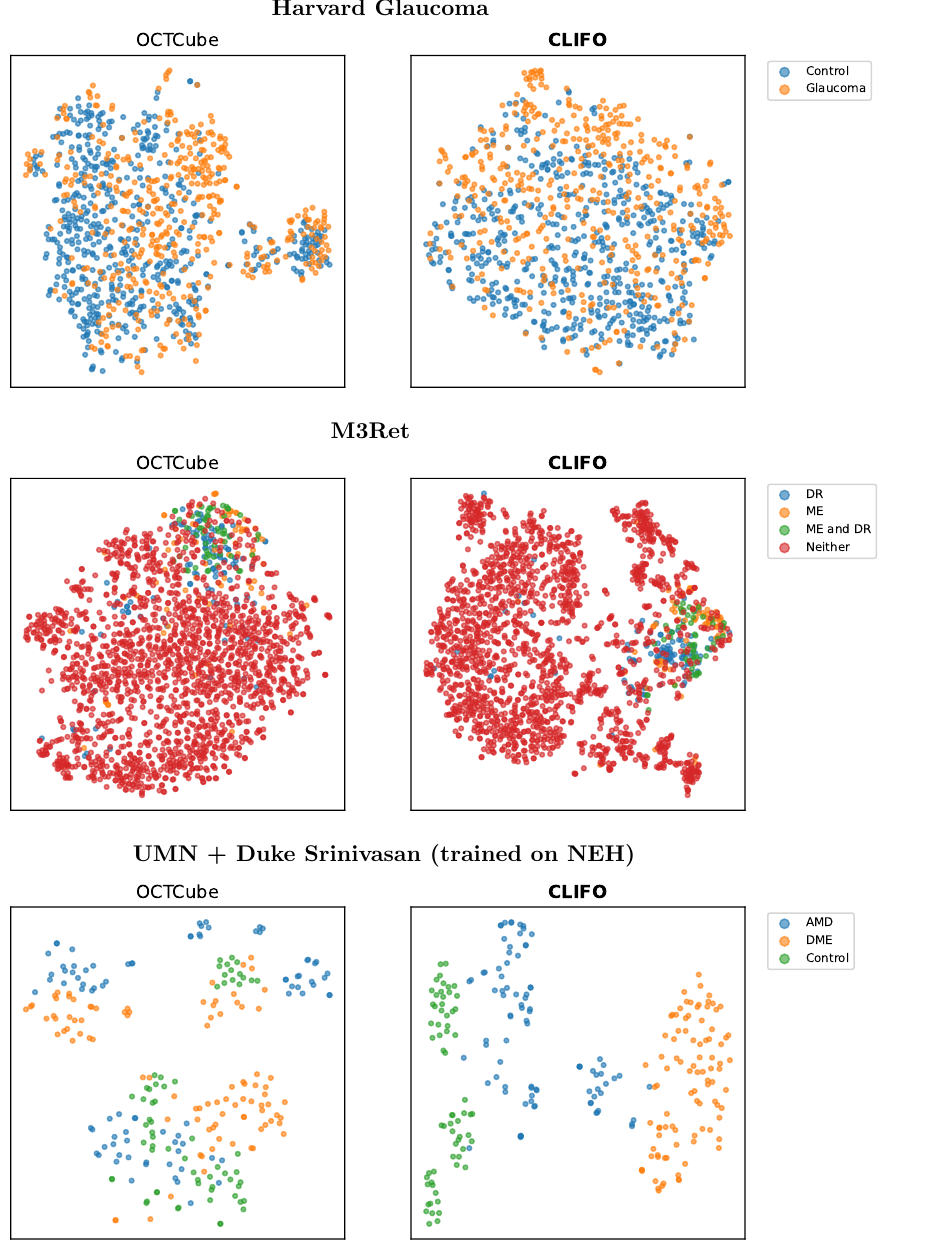}
    \caption{\textit{(continued)}}
\end{figure}
\begin{figure}[p]
    \ContinuedFloat
    \centering
    \includegraphics[width=\linewidth]{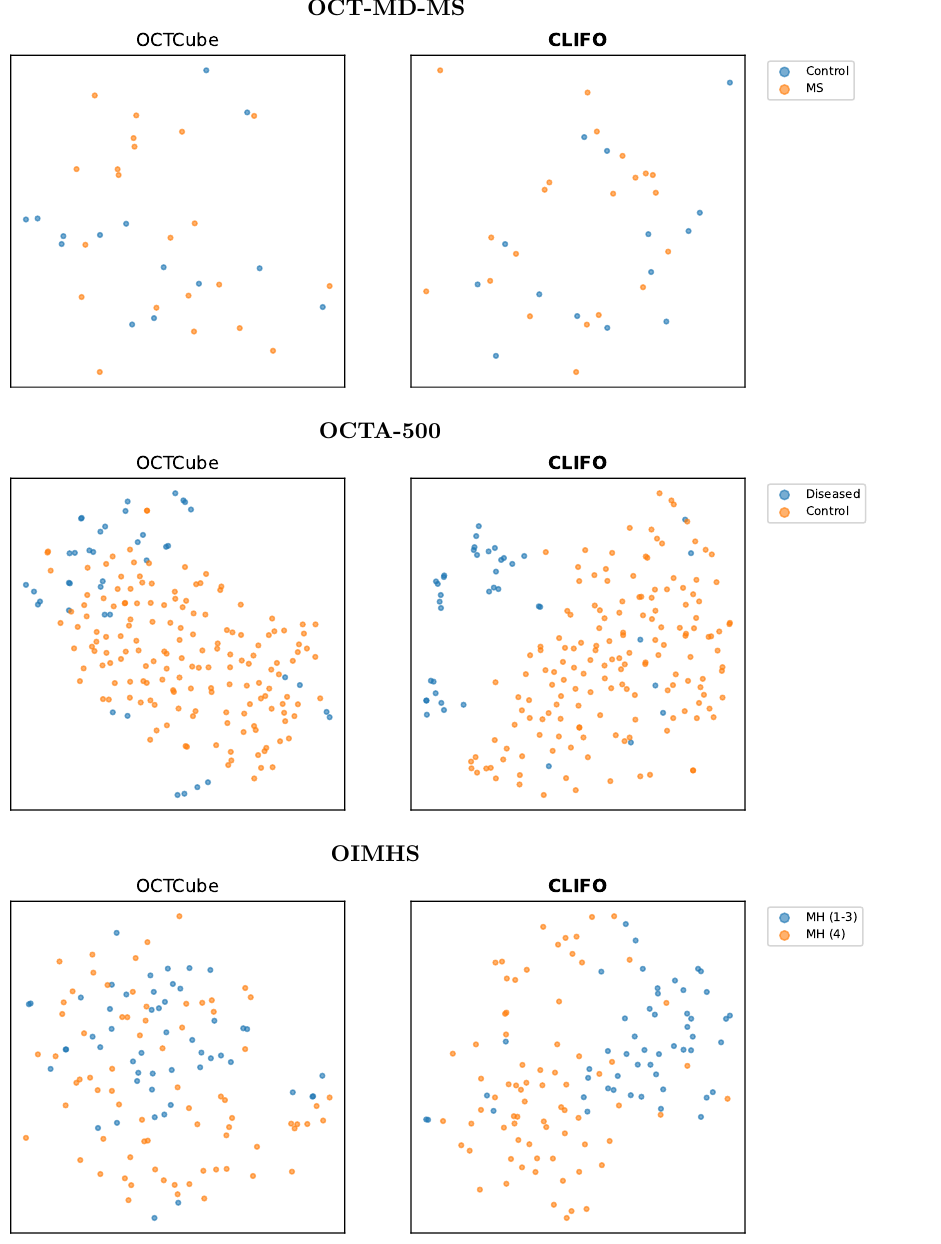}
    \caption{\textit{(continued)}}
\end{figure}
\begin{figure}[p]
    \ContinuedFloat
    \centering
    \includegraphics[width=\linewidth]{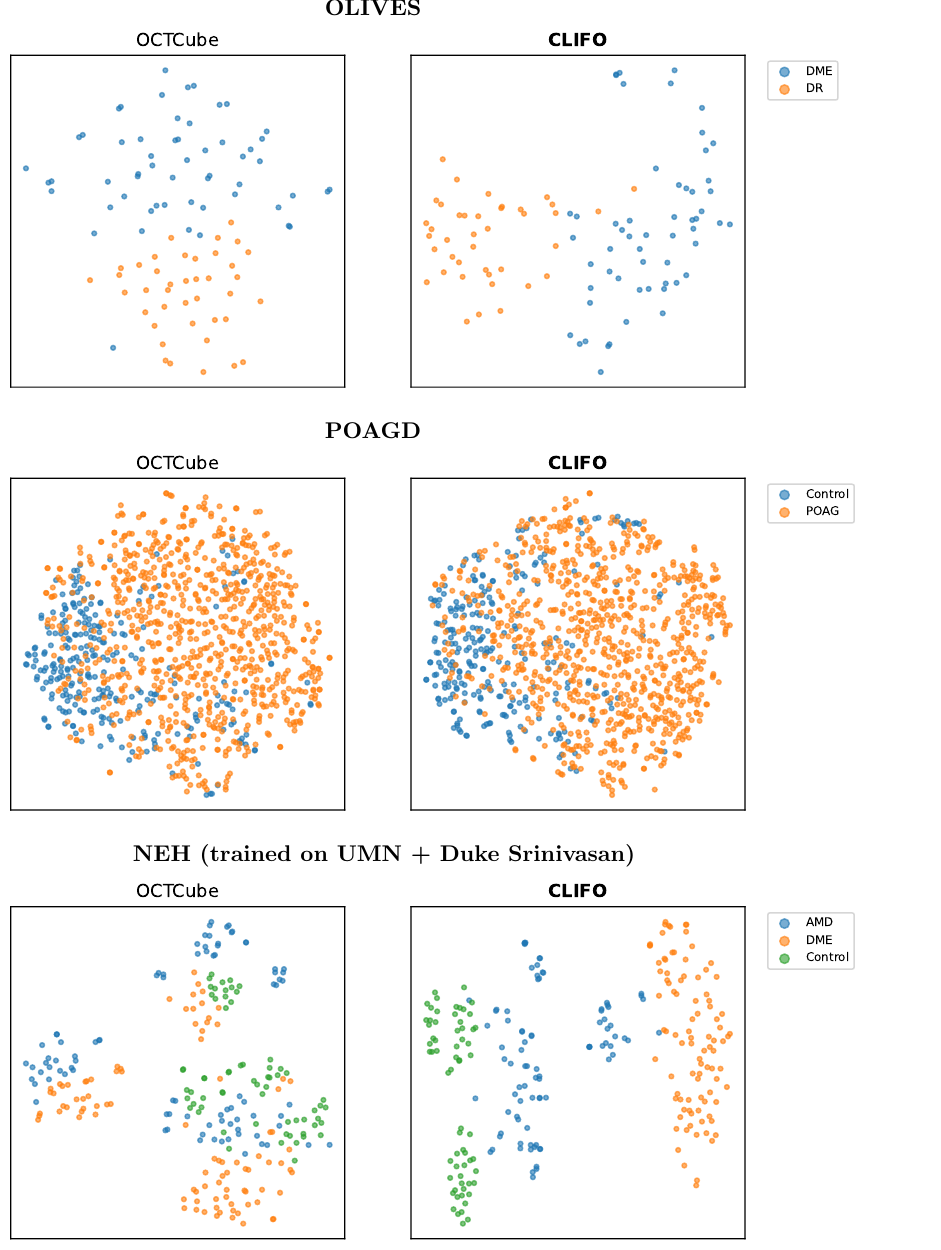}
    \caption{\textit{(continued)}}
\end{figure}

\clearpage
\section{Supplementary Note 5: Report generation analysis demonstrates semantic alignment of \mname's representations} %
\label{sec:s:report_generation}

In the second stage of the pretraining, the VFE of \mnames was trained to integrate the features of all B-scans and to predict the associated clinical report using an MLLM.
This means that, in order to work properly, the model should produce clinically meaningful representations that are compatible with the MLLM.
If this is the case, the MLLM should be able to generate reports that are consistent with the content of the OCT volume.
While report generation is not the main goal of \mname, and the use of the generated reports was intended solely as an auxiliary signal for the pretraining of the VFE, we performed a preliminary evaluation of report generation, for two main reasons: first, to verify that the second pretraining stage works as intended, and that our model is compatible with the selected MLLM; and second, to assess the quality of the generated reports as a proxy measurement of the quality of the learned volume representations.
Reflecting these goals, we performed two corresponding evaluations.

As we did in our ablation study, report generation was evaluated using BLEU-4~\cite{papineni2002bleu} and ROUGE-L~\cite{lin2004rouge} metrics as well as Triplet-F1, which measures the overlap of extracted triplets of the form \texttt{(finding, relation, location)}.
The evaluation was performed on a held-out validation set of 1\,658 volumes with associated reports.
Our model achieved a BLEU-4 of 0.040, ROUGE-L of 0.527, and Triplet-F1 (micro-average) of 0.643.
For reference, a recent retinal-specific VLM, RetinaVLM-Specialist~\cite{holland2025retinavlm}, reported BLEU-4=0.078 and ROUGE-L=0.292 for OCT report generation in English.
The same paper~\cite{holland2025retinavlm} reports that the general-purpose medical VLM LLaVA-Med~\cite{li2023llavamed} scores substantially lower (BLEU-4=0.012, ROUGE-L=0.129) when applied to retinal images~\cite{holland2025retinavlm}.

For the second part, we selected a representative dataset with categorical diagnostic labels (OCTAVE~\cite{kermany2025octave}, 6 classes, $N$=198) and mapped each generated report to a predicted diagnosis using a rule-based keyword classifier, checking for disease-specific German clinical terms (e.g., ``Drusen'', ``epiretinale Membran'') in priority order, with a fallback to ``normal'' only when no disease-specific finding was mentioned.
This analysis achieved an MCC of 0.606, with BAcc of 0.614 and accuracy of 0.692, suggesting that the generated reports are clinically meaningful and representations are aligned with the MLLM.

\clearpage
\section{Supplementary Note 6: Downstream datasets}%
\label{sec:s:datasets}

Supplementary Table~\ref{tab:downstream_datasets} provides a summary of all the datasets used in the preliminary and the downstream evaluation of the model.
For volume classification and retrieval tasks, we use full volumes.
For B-scan classification, we use B-scan-based datasets as well as volumetric datasets, by using the central B-scan of each volume.
For segmentation, all B-scans of each volume are used.

\paragraph{Dataset-specific processing notes.}
\begin{itemize}\setlength\itemsep{0pt}
    \item \textbf{AROI.} Patient with ID 14 was discarded due to inconsistent annotations.
    \item \textbf{BanglaOCT2025.} Full raw volumes were used.
        Splits were rebuilt at the patient level (40/30/30) due to the small size of the official validation/test sets.
    \item \textbf{GAMMA.} Volumes were taken from the full-resolution acquisition (256 B-scans), rather than the reduced 25-B-scan export also provided by the challenge.
    \item \textbf{Duke iAMD.} For this dataset, given the very large number of B-scans per volume and the partial annotations (not all pixels are labeled), we used only the B-scans of the volumes with at least 70\% of pixels annotated.
    \item \textbf{Kermany, OCT-C8.} Only the official validation and test sets were used, as the vast official training sets are not needed for training effective linear heads.
        Instead, validation set was split 60/40 into train/val.
    \item \textbf{M3Ret.} The four classes were derived by combining the original ME and DR fields: Neither, ME, DR, and ME\_DR (i.e., both).
        Samples with inconsistent combinations were excluded.
    \item \textbf{MMC-AMD.} A small, consistent noise patch was applied to the bottom-left corner of every image to remove an identifying scale bar present in some but not all classes, to avoid shortcut learning.
    \item \textbf{OAEFD.} Splits were performed at the patient level; DME and DR labels define two separate classification tasks with different sample counts due to missing DR labels.
    \item \textbf{OCTA-500.} Due to very small per-disease sample counts, CNV, DR, and AMD cases were merged into a single Diseased class, contrasted with Control.
    \item \textbf{OCTAVE.} We restricted the classes to segment to those related to the retinal layers and lesions.
    \item \textbf{OIMHS.} For B-scan-level classification, the representative B-scan per volume was selected as the one with the largest macular-hole lesion area (rather than the central slice), based on the segmentation annotations provided by the dataset.
        Macular-hole stages 1--3 were merged into a single class due to very small sample counts.
    \item \textbf{OLIVES.} For OLIVES, only baseline OCT volumes were used (i.e., the first visit of each patient), as follow-up visits included treatment effects not reflected in disease labels.
    \item \textbf{RETOUCH.} Expert annotations from the Medical University of Vienna were used as ground truth for the test set.
    \item \textbf{RVO-ME.} Image \texttt{72_1.jpg} was moved from train split to test, as all the other B-scans from the same volume are in that split.
    \item \textbf{MARIO.} Focused on AMD disease, the dataset includes four classes: \textit{reduced}, \textit{stable}, \textit{worsened}, and \textit{other}, which includes samples which cannot be properly classified into the other classes due to artifacts or other issues.
\end{itemize}

\clearpage

{\footnotesize
\begin{longtable}{l|l|r|l|l}
    \caption{\textbf{Details of the downstream classification and segmentation datasets.}
    \#B denotes the number of B-scans per volume, if applicable (only top 3 most frequent counts shown for datasets with variable volume sizes).
    For datasets with segmentation labels, we also report the exact number of B-scans used for training and evaluation.
    }
    \label{tab:downstream_datasets} \\
    \toprule
    \textbf{Dataset} & \textbf{Countries} & \textbf{\#Samples (\#B)} & \textbf{Classes (\#Samples)} & \textbf{Devices} \\
    \midrule
    \endfirsthead
    \multicolumn{5}{c}{{\tablename\ \thetable{: Downstream datasets} -- \textit{(continued)}}} \\
    \toprule
    \textbf{Dataset} & \textbf{Countries} & \textbf{\#Samples (\#B)} & \textbf{Classes (\#Samples)} & \textbf{Devices} \\
    \midrule
    \endhead
    \midrule
    \multicolumn{5}{r}{\textit{continues on next page}} \\
    \endfoot
    \bottomrule
    \endlastfoot
    AMD-DME-3D~\cite{huang2026amddme3d} & China
    & 104 (512/305/350) & \underline{Classification:} & BM-400K \\
    & & & ~~~~AMD (62) & (SS-OCT) \\
    & & & ~~~~DME (42) & \\
    & & 31\,363 B-scans & \underline{Segmentation}: & \\
    & & & ~~~~IRF & \\
    & & & ~~~~PED & \\
    \midrule
    AMD-SD~\cite{hu2024amdsd} & China
    & 156 (20/10/30) & \underline{Segmentation}: & Cirrus \\
    & & 3\,049 B-scans & ~~~~SRF & \\
    & & & ~~~~IRF & \\
    & & & ~~~~PED & \\
    & & & ~~~~IS/OS & \\
    & & & ~~~~SHRM & \\
    \midrule
    AROI~\cite{melinscak2021aroi} & Croatia
    & 23 (128) & \underline{Segmentation}: & Cirrus \\
    & & [Avg. labeled: 48] & ~~~~ILM-IPL/INL & \\
    & & 1\,105 B-scans & ~~~~IPL/INL-RPE & \\
    & & & ~~~~RPE-BM & \\
    & & & ~~~~Cyst & \\
    & & & ~~~~PED & \\
    & & & ~~~~SRF & \\
    \midrule
    BanglaOCT2025~\cite{banglaoct2025} & Bangladesh
    & 200 (128/3/2) & \underline{Classification:} & NIDEK RS-330 \\
    & & & ~~~~NonAMD (85) & NIDEK RS-3000 \\
    & & & ~~~~WetAMD (61) & \\
    & & & ~~~~DryAMD (54) & \\
    \midrule
    Duke DME~\cite{chiu2015dukedme} & USA
    & 10 (11) & \underline{Segmentation}: & Spectralis \\
    & & 110 B-scans & ~~~~ILM & \\
    & & & ~~~~NFL & \\
    & & & ~~~~IPL & \\
    & & & ~~~~INL & \\
    & & & ~~~~OPL & \\
    & & & ~~~~ISM & \\
    & & & ~~~~OS & \\
    & & & ~~~~Fluid & \\
    \midrule
    Duke iAMD~\cite{farsiu2014dukeiamd} & USA
    & 383 (100) & \underline{Classification:} & Bioptigen \\
    & & [Partially labeled]& ~~~~Control (115) & \\
    & & & ~~~~iAMD (268) & \\
    & & 8\,891 B-scans & \underline{Segmentation}: & \\
    & & & ~~~~ILM--Inner RPEDC & \\
    & & & ~~~~Inner RPEDC--BM & \\
    \midrule
    Duke Srinivasan~\cite{srinivasan2014fully} & USA
    & 45 (97/61/37) & \underline{Classification:} & Spectralis \\
    & & & ~~~~Control (15) & \\
    & & & ~~~~AMD (15) & \\
    & & & ~~~~DME (15) & \\
    \midrule
    GAMMA~\cite{wu2023gamma} & China
    & 100 (256) & \underline{Classification:} & Triton \\
    & & & ~~~~Control (50) & \\
    & & & ~~~~Early glaucoma (26) & \\
    & & & ~~~~Int./adv. glaucoma (24) & \\
    \midrule
    GOALS~\cite{fang2022goals} & China
    & 100 (-) & \underline{Classification:} & Triton \\
    & & & ~~~~Control (50) & \\
    & & & ~~~~Glaucoma (50) & \\
    & & 100 B-scans & \underline{Segmentation}: & \\
    & & & ~~~~RNFL & \\
    & & & ~~~~GCIPL & \\
    & & & ~~~~Choroid & \\
    \midrule
    Harvard Glaucoma~\cite{luo2023harvard} & USA
    & 1\,000 (200) & \underline{Classification:} & Cirrus \\
    & & & ~~~~Control (557) & \\
    & & & ~~~~Glaucoma (443) & \\
    \midrule
    Kermany~\cite{kermany2018dataset,kermany2018identifying} & USA
    & 15\,323 & \underline{Classification:} & Spectralis \\
    & China & & ~~~~NORMAL (5\,233) & \\
    & & & ~~~~DME (2\,197) & \\
    & & & ~~~~CNV (6\,328) & \\
    & & & ~~~~Drusen (1\,565) & \\
    \midrule
    MARIO~\cite{zeghlache2025mario} & France
    & 29\,847 pairs (-) & \underline{Change detection:} & Spectralis \\
    & & & ~~~~Reduced (4\,280) & \\
    & & & ~~~~Stable (20\,141) & \\
    & & & ~~~~Worsened (3\,114) & \\
    & & & ~~~~Other (2\,312) & \\
    \midrule
    M3Ret~\cite{liu2025m3ret} & China
    & 2\,026 (128) & \underline{Classification:} & Cirrus \\
    & & & ~~~~Neither (1\,793) & \\
    & & & ~~~~DR (103) & \\
    & & & ~~~~ME (73) & \\
    & & & ~~~~ME\_DR (57) & \\
    \midrule
    MMC-AMD~\cite{wang2022mmcamd} & China
    & 1\,289 (-) & \underline{Classification:} & Topcon \\
    & & & ~~~~Control (196) & Heidelberg \\
    & & & ~~~~DryAMD (106) & \\
    & & & ~~~~PCV (380) & \\
    & & & ~~~~WetAMD (607) & \\
    \midrule
    NEH~\cite{rasti2017nooreyehospital} & Iran
    & 148 (18/19/30) & \underline{Classification:} & Spectralis \\
    & & & ~~~~Control (50) & \\
    & & & ~~~~DME (50) & \\
    & & & ~~~~AMD (48) & \\
    \midrule
    OAEFD~\cite{hughescano2022oaefd} & Mexico
    & 1\,113 (-) & \underline{Classification (DME):} & -- \\
    & & & ~~~~No\_DME (946) & \\
    & & & ~~~~DME (167) & \\
    & & 513 (-) & \underline{Classification (DR):} & \\
    & & & ~~~~No\_DR (341) & \\
    & & & ~~~~NPDR (119) & \\
    & & & ~~~~PDR (53) & \\
    \midrule
    OCTA-500~\cite{li2024octa500} & China
    & 200 (304) & \underline{Classification:} & RTVue-XR \\
    & & & ~~~~Control (160) & \\
    & & & ~~~~Diseased (40) & \\
    \midrule
    OCT-C8~\cite{naren2021c8} & --
    & 5\,600 (-) & \underline{Classification:} & -- \\
    & & & ~~~~AMD (700) & \\
    & & & ~~~~CNV (700) & \\
    & & & ~~~~CSR (700) & \\
    & & & ~~~~DME (700) & \\
    & & & ~~~~DR (700) & \\
    & & & ~~~~Drusen (700) & \\
    & & & ~~~~MH (700) & \\
    & & & ~~~~Control (700) & \\
    \midrule
    OCT-MD-MS~\cite{he2019octmdms} & USA
    & 35 (49) & \underline{Classification:} & Spectralis \\
    & & & ~~~~Control (14) & \\
    & & & ~~~~MS (21) & \\
    \midrule
    OCTAVE~\cite{kermany2025octave} & USA
    & 198 (19) & \underline{Classification:} & Spectralis \\
    & & & ~~~~CNV (20) & \\
    & & & ~~~~DME (29) & \\
    & & & ~~~~Drusen (20) & \\
    & & & ~~~~ERM (50) & \\
    & & & ~~~~GA (9) & \\
    & & & ~~~~Control (70) & \\
    & & 3\,762 B-scans & \underline{Segmentation}: & \\
    & & & ~~~~SRM & \\
    & & & ~~~~HRM & \\
    & & & ~~~~FLU & \\
    & & & ~~~~HTD & \\
    & & & ~~~~RPE & \\
    & & & ~~~~RET & \\
    & & & ~~~~HYA & \\
    & & & ~~~~RHS & \\
    & & & ~~~~ERM & \\
    & & & ~~~~SES & \\
    \midrule
    OCTDL~\cite{kulyabin2024octdl} & Russia
    & 2\,063 (-) & \underline{Classification:} & RTVue XR \\
    & & & ~~~~Control (332) & \\
    & & & ~~~~AMD (1\,230) & \\
    & & & ~~~~DME (147) & \\
    & & & ~~~~ERM (155) & \\
    & & & ~~~~RAO (22) & \\
    & & & ~~~~RVO (101) & \\
    & & & ~~~~VID (76) & \\
    \midrule
    OCTID~\cite{gholami2020octid} & India
    & 572 (-) & \underline{Classification:} & Cirrus \\
    & & & ~~~~Control (206) & \\
    & & & ~~~~MH (102) & \\
    & & & ~~~~AMD (55) & \\
    & & & ~~~~CSR (102) & \\
    & & & ~~~~DR (107) & \\
    \midrule
    OIMHS~\cite{ye2023oimhs} & China
    & 125 (19/37/49) & \underline{Classification:} & Spectralis \\
    & & & ~~~~MH stage 1--3 (51) & \\
    & & & ~~~~MH stage 4 (74) & \\
    & & 3\,859 B-scans & \underline{Segmentation}: & \\
    & & & ~~~~Retina & \\
    & & & ~~~~Choroid & \\
    & & & ~~~~Macular hole & \\
    & & & ~~~~IRF & \\
    \midrule
    OLIVES~\cite{prabhushankar2022olives} & USA
    & 96 (49) & \underline{Classification:} & Spectralis \\
    & & & ~~~~DME (56) & \\
    & & & ~~~~DR (40) & \\
    \midrule
    POAGD~\cite{maetschke2019poagd} & USA
    & 1\,110 (64) & \underline{Classification:} & Cirrus \\
    & & & ~~~~Control (263) & \\
    & & & ~~~~POAG (847) & \\
    \midrule
    RETOUCH~\cite{bogunovic2019retouch} & Austria,
    & 112 (128/49) & \underline{Segmentation}: & Spectralis \\
    & Netherlands & 9\,863 B-scans & ~~~~IRF & Cirrus \\
    & & & ~~~~SRF & Triton \\
    & & & ~~~~PED & \\
    \midrule
    RVO-ME~\cite{xiong2026rvome} & China
    & 146 (21/20/22) & \underline{Segmentation}: & Cirrus \\
    & & 3\,012 B-scans & ~~~~SRF & \\
    & & & ~~~~IRF & \\
    \midrule
    UMN~\cite{rashno2018umn} & USA
    & 53 (25) & \underline{Classification:} & Spectralis \\
    & & & ~~~~DME (29) & \\
    & & & ~~~~AMD (24) & \\
    & & 1\,037 B-scans & \underline{Segmentation}: & \\
    & & & ~~~~Fluid/cyst & \\
\end{longtable}
}